\documentclass{article}
\usepackage{iclr2027_conference,times}

\usepackage{amsmath,amssymb}
\usepackage{graphicx}
\usepackage{float}
\usepackage{booktabs}
\usepackage{xcolor}
\usepackage{enumitem}
\usepackage{tabularx}
\usepackage{placeins}
\usepackage{wrapfig}
\usepackage[hidelinks]{hyperref}

\title{TacFRS: Plug-in Flow Reversal for High-Frequency Tactile Revision of VLA Models}
\iclrfinalcopy
\author{%
  \large Chaoyi Liu\textsuperscript{1}, Kaiyue Chen\textsuperscript{2},
  Junlai Li\textsuperscript{3}, Rongxuan Zhang\textsuperscript{4},\\
  \large\bfseries Tianjian Xu\textsuperscript{1}, Qin Huang\textsuperscript{5},
  Hao Su\textsuperscript{4}, Rui Chen\textsuperscript{1}, Jing Xu\textsuperscript{7}\\[4pt]
  \small \textsuperscript{1,7}Tsinghua University \quad
  \textsuperscript{2}Xi'an Jiaotong-Liverpool University\\
  \small \textsuperscript{3}Shanghai Jiao Tong University \quad
  \textsuperscript{4}Sudo AI\\
  \small \textsuperscript{5}Huazhong University of Science and Technology%
}

\begin{document}
\maketitle
\pagestyle{plain}

\begin{abstract}

Vision-language-action (VLA) models offer strong behavioral priors for robotic manipulation, but contact-rich tasks demand rapid feedback that infrequent visual policy updates cannot readily provide. We introduce Tactile Flow Reversal Steering (TacFRS), a lightweight framework that equips pretrained flow-based VLAs with high-frequency tactile action correction while keeping the base policy frozen. TacFRS uses finite-step flow reversal as an action encoding mechanism, mapping predicted action chunks into observation-conditioned structured noise. This representation connects a slow VLA to a fast tactile-conditioned decoder through an asymmetric encoding--decoding architecture. Using this representation, the latest tactile observations, and proprioception, the decoder revises each action between base-policy updates without requiring the VLA to learn a new latent action space. To preserve pretrained behavior while enabling contact-dependent adaptation, we introduce tactile-gated supervision that interpolates between base-policy actions and expert demonstrations according to tactile deviation from a contact-free reference, together with conditional flow matching and endpoint reconstruction objectives. Across four real-world single-arm and bimanual manipulation tasks, TacFRS improves every evaluated task for both backbones, increasing average success from 28.75\% to 41.25\% for SmolVLA and from 53.75\% to 67.50\% for $\pi_{0.5}$. Offline analyses further show that low tactile deviations leave base-policy actions nearly unchanged, whereas high deviations induce larger corrections that reduce ground-truth action error on average.
\end{abstract}

\section{Introduction}
\label{sec:intro}

Vision--language--action models (VLAs) provide robots with a general interface for generating actions from visual observations, but reliable physical manipulation also requires contact sensing. Tactile sensing provide complementary information about local contact, enabling robots to adjust actions after contact occurs \citep{calandra2018more,lee2019making}. However, integrating tactile into VLAs must satisfy three requirements: synchronized visual-tactile demonstrations are harder to collect at scale than vision-only ones\citep{jones2025beyond,higuera2025sparsh}; Vision and language should describe the global scene and task intent, while touch mainly reflects local contact constraints \citep{xue2025rdp,wu2026vital,zhang2026touchguide}; VLAs typically execute actions open-loop with low-frequency updates, whereas contact dynamics can change much faster and require higher-frequency closed-loop feedback \citep{xue2025rdp,li2026favla,wang2026lift}. 

Existing works have explored these directions at different levels. N$_0$-VTLA, Sparsh, and UniT learn tactile priors and transferable representations through pretraining \citep{neoteai2026n0vtla,higuera2025sparsh,xu2025unit}; TouchGuide and DECO further integrate touch into action generation \citep{zhang2026touchguide,li2026deco}; and VLA-Touch uses a separate controller to refine VLA actions \citep{bi2025vlatouch}. However, these methods have not jointly achieved high-frequency tactile closed-loop control independent of base-policy updates and lightweight adaptation using only small-scale data. Reactive Diffusion Policy (RDP) combines low-frequency diffusion over action latents learned by an asymmetric tokenizer with high-frequency tactile-conditioned decoding, enabling closed-loop feedback within action chunks~\citep{xue2025rdp}. However, its slow policy must be trained to predict tokenizer-specific latents, limiting reuse of pretrained VLAs and their behavioral priors. This raises a central question: \textbf{Can we directly use a VLA, which is pretrained on large-scale vision-only demonstrations, to construct action representations and train an independent, lightweight tactile-conditioned action revision model that operates at high frequency without updating the VLA model?}

One key to addressing this problem lies in designing an effective information interface between the VLA and the action revision network. Conditioning on vision, touch, and VLA-generated actions may let the revision network bypass touch by relying on visual or state cues~\citep{jones2025beyond,huang2022modality}, while using only touch and VLA-generated actions may provide insufficient task context for choosing the appropriate correction~\citep{wu2026vital}. 
Flow reversal offers inspiration for constructing such an interface \citep{rout2024semantic,wang2025taming}. In robot manipulation, finite-step reverse flow integration has been shown to approximately preserve reference behavior in structured noise, which can then be used to steer outputs toward neighboring action modes of the base policy~\citep{tang2026frs}. Subsequent work has further used noise representations to guide behavior generation~\citep{lu2026unisteer,murray2026flowdagger,cao2026segdiff}.These findings motivate us to use structured noise obtained through finite-step approximate flow reversal as an action representation.

\begin{figure}[t]
  \centering
  \includegraphics[width=\linewidth]{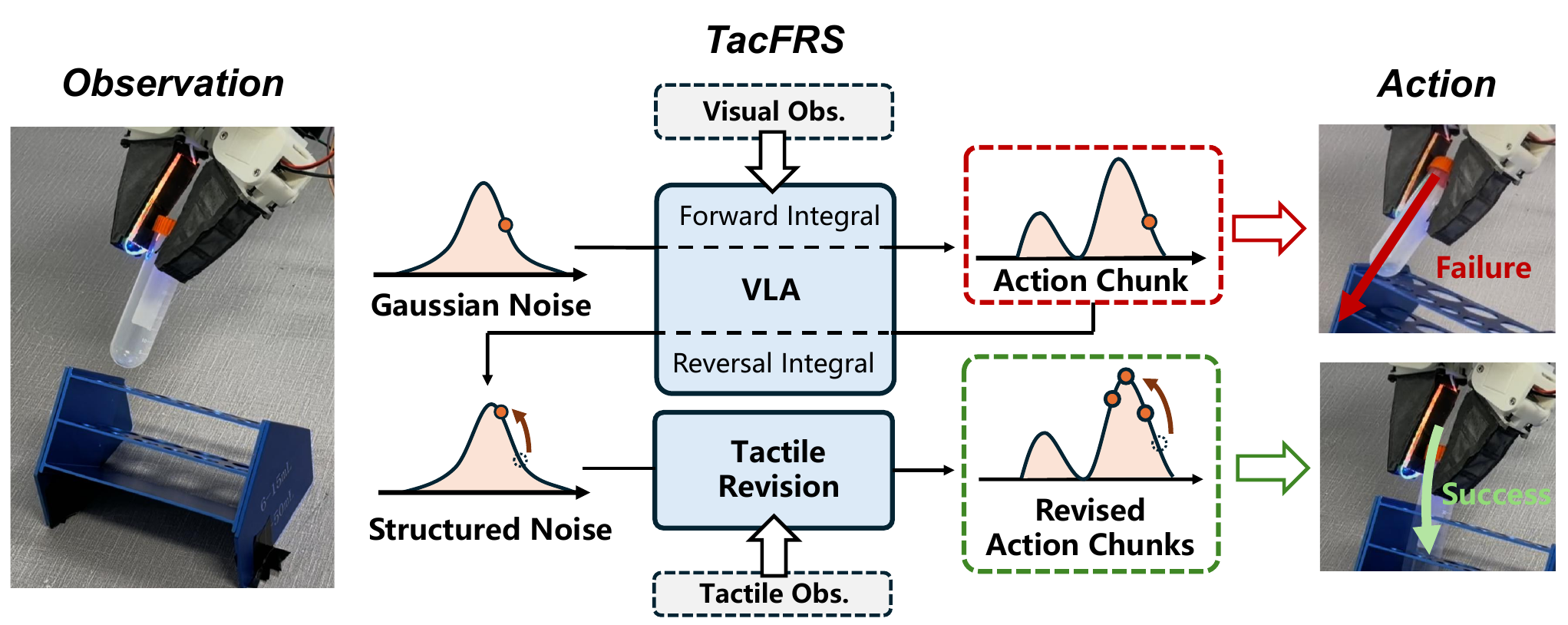}
  \caption{\textbf{Overview of TacFRS. }Flow reversal encodes a frozen VLA's predicted actions into structured noise, which a tactile-conditioned decoder uses for high-frequency action revision. The insertion example illustrates tactile-guided correction.}
  \label{fig:tacfrs-overview}
\end{figure}

Building on these ideas, \textbf{we propose Tactile Flow Reversal Steering (TacFRS), a plug-and-play method for tactile-guided action revision that can be attached to existing VLAs without modifying the base policy.} 
The VLA generates preliminary actions from vision, language, and proprioception, then integrates them backward under the same conditions to obtain approximate structured noise. This flow reversal provides low-frequency action encoding, while a tactile-conditioned revision network initialized with the resulting noise generates revised actions at high frequency. Together, they form an asymmetric conditional encoder–decoder pair, with structured noise serving as a high-level latent action representation. We train the revision network with tactile-gated supervision that encourages reconstruction of VLA-generated actions when little correction is needed and assigns greater weight to expert actions when contact requires adjustment.

Our main contributions are as follows:
\begin{enumerate}
    \item We propose TacFRS, which uses finite-step flow reversal of a pretrained VLA for action encoding and connects low-frequency policy inference with high-frequency tactile revision through asymmetric encoding and decoding. We also design tactile-gated supervision to balance preserving base behavior and learning contact-related corrections.
    \item We validate the method on real-robot contact-rich manipulation tasks. Experiments show that TacFRS consistently improves the performance of different base VLAs using tactile feedback and outperforms the compared visuo-tactile fusion policies on the evaluated tasks.
    \item Through action reconstruction, observation-condition swapping, and comparative loss analysis, we examine the utility of the inverted representation and the role of tactile revision, distinguishing the influence of touch on output behavior from its contribution to action prediction quality.
\end{enumerate}

\section{Related Work}
\label{sec:related}

\paragraph{Tactile-augmented policies.}
Tactile sensing complements vision with contact cues~\citep{yuan2017gelsight,lambeta2020digit}.
Visuo-tactile learning supports manipulation~\citep{calandra2017success,calandra2018more,lee2019making,li2022seehearfeel,chen2023vtt,huang2024vitac}.
Multimodal datasets support tactile learning~\citep{yang2022touchgo,gao2023objectfolder,fu2024tvl,wu2025freetacman}.
Pretraining learns reusable tactile representations~\citep{guzey2023tdex,yang2024unitouch,zhao2024t3,higuera2025sparsh,feng2025anytouch,liu2025vitamin,feng2026anytouch2}.
Language grounding and world models enable reasoning and prediction~\citep{yu2024octopi,higuera2026vtwm,huang2026vitacworld}.
VT-Refine fine-tunes policies; DECO adds adapters; VLA-Touch combines semantic feedback with diffusion-based action refinement~\citep{huang2025vtrefine,li2026deco,bi2025vlatouch}.
TacFRS instead links a frozen VLA to a tactile revision network through inversion, with tactile-adaptive supervision balancing behavior preservation and contact-dependent correction.

\paragraph{Slow--fast visuo-tactile control.}
Chunked and hierarchical policies model extended behavior~\citep{chi2023diffusionpolicy,zhao2023,ze2024dp3,ma2024hdp}.
Generalist VLAs supply behavioral priors~\citep{kim2024openvla,black2024pi0,kim2025oft}.
Distillation and asynchronous execution reduce latency~\citep{prasad2024consistencypolicy,black2025rtc}.
Force-aware policies support reactive control~\citep{he2024foar,chen2026implicitrdp,zhuo2026fardp,wang2026tacmamba,zhou2026touchworld}.
LIFT adds a force-conditioned action expert~\citep{wang2026lift}; FAVLA adapts action-expert frequency to predicted force changes~\citep{li2026favla}.
Reactive Diffusion Policy combines tokenizer-based latent diffusion with fast tactile decoding~\citep{xue2025rdp}.
TacFRS uses approximate VLA flow inversion and a separate tactile decoder to revise actions between base-policy updates, preserving the original action-generation interface.

\paragraph{Flow inversion and policy steering.}
Diffusion and flow models connect data with noise~\citep{ho2020ddpm,song2021ddim,song2021sde,lipman2023,liu2023rectifiedflow,albergo2023interpolants}.
Image inversion and editing preserve reference structure~\citep{meng2022sdedit,hertz2022prompt,mokady2023nulltext,wallace2023edict,rout2024semantic,wang2025taming}.
Guidance and policy optimization steer generation and decision-making~\citep{dhariwal2021guided,ho2022cfg,janner2022diffuser,ajay2023decisiondiffuser,wagenmaker2025dsrl}.
Flow Reversal Steering inverts reference actions into noise, then decodes related action modes~\citep{tang2026frs}.
TouchGuide and ViTaL apply tactile steering~\citep{zhang2026touchguide,wu2026vital}.
TacFRS learns supervised contact-dependent revisions from inverted representations using a separate tactile-conditioned flow decoder.

\section{Preliminaries}
\label{sec:problem}

\paragraph{Flow Matching and Reversal.}
Flow matching learns a velocity field that transports Gaussian noise to actions conditioned on observation $\boldsymbol{o}$~\citep{lipman2023}:
\begin{equation}
    \frac{\mathrm{d}\boldsymbol{a}^{(t)}}{\mathrm{d}t}
    = \boldsymbol{v}_\theta\!\left(
        \boldsymbol{a}^{(t)},t \mid \boldsymbol{o}\right),
    \qquad
    \boldsymbol{a}^{(0)}
    \sim \mathcal{N}(\boldsymbol{0},\boldsymbol{I}),
\end{equation}
where $t\in[0,1]$ is flow time.
The exact flow map $\mu_\theta$ gives
$\boldsymbol{a}^{(1)}
=\mu_\theta(\boldsymbol{a}^{(0)},\boldsymbol{o})$. Under well-posed dynamics, integrating the same velocity field backward from $t=1$ to $0$ with $\boldsymbol{o}$ fixed yields $\hat{\boldsymbol{a}}^{(0)}
\approx\mu_\theta^{-1}(\boldsymbol{a}^{(1)},\boldsymbol{o})$~\citep{wang2025taming,deng2024,duan2026}.
Following~\citet{tang2026frs}, we view the recovered latent as \textbf{structured noise} retaining the original action sequence's behavioral structure, and use it to represent the VLA's high-level task strategy.

\paragraph{Asymmetric Conditional Encoding.} Latent-variable models can use different conditions or modalities for encoding and decoding:
\begin{equation}
    \boldsymbol{z} = E(\boldsymbol{x},\boldsymbol{c}_{\mathrm{enc}}),
    \qquad
    \hat{\boldsymbol{y}} = D(\boldsymbol{z},\boldsymbol{c}_{\mathrm{dec}}),
    \label{eq:asymmetric-conditioning}
\end{equation}
This design combines encoded information with decoding-time attributes in conditional generation and representation learning~\citep{lample2017,zhu2017,huang2018,lee2018}. In latent plan and action models, high-level task intent is encoded from overall observations into latent action representations and decoded into low-level actions conditioned on task-relevant tactile, visual, or state observations~\citep{lynch2020,zhao2023,xue2025rdp}.
\section{Method}
\label{sec:method}

Tactile Flow Reversal Steering (TacFRS) enables high-frequency tactile correction of VLA-generated actions through a plug-in tactile revision (TR) network while preserving the capabilities of the underlying VLA. In Sec.~4.1, we detail the core components and policy architecture of TacFRS. In Sec.~4.2, we describe the loss functions designed to enable tactile correction while retaining the VLA's capabilities.

\subsection{TacFRS Policy Architecture}

\begin{figure}[t]
  \centering
  \includegraphics[width=\linewidth]{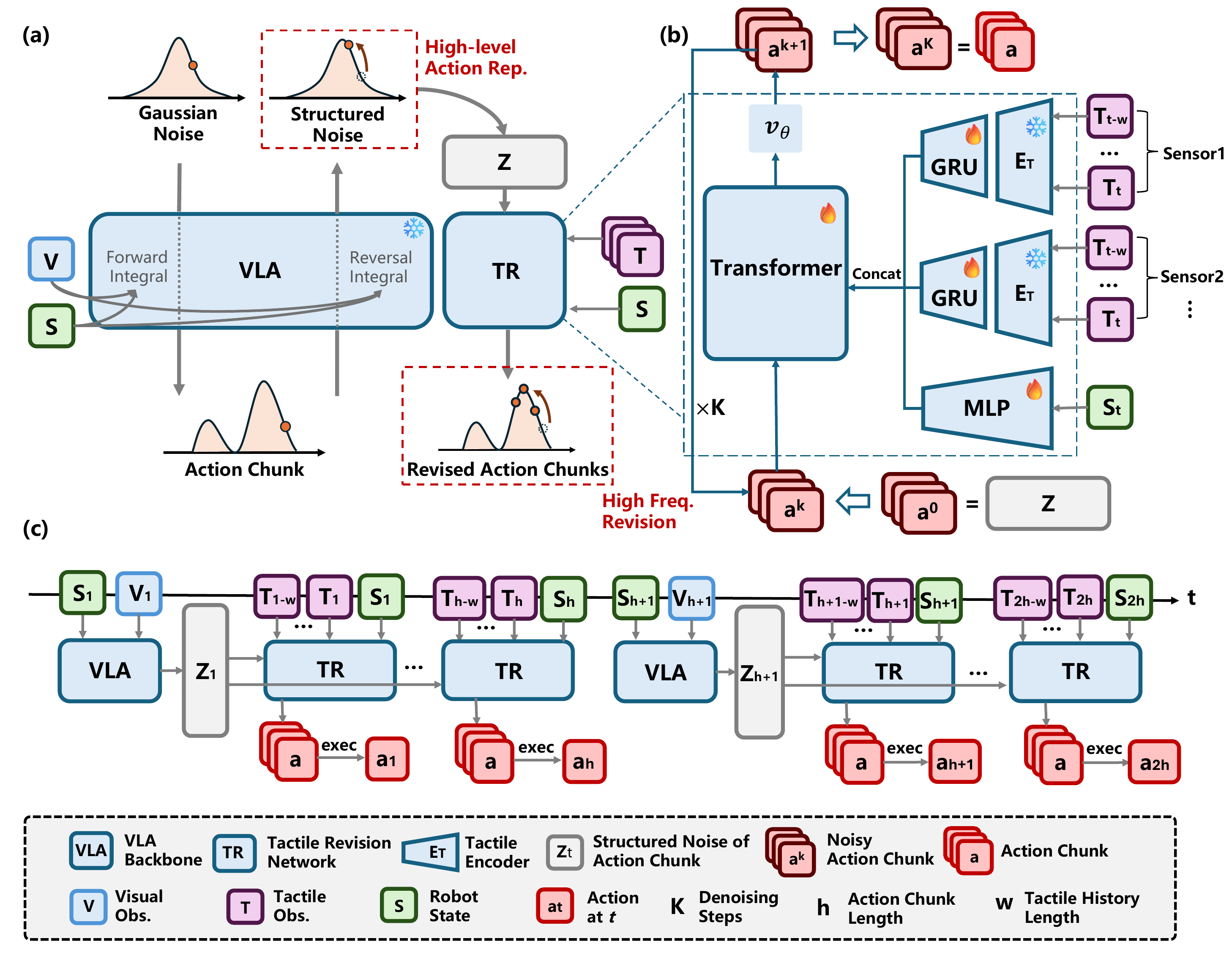}
  \caption{\textbf{TacFRS architecture and execution.} \textbf{(a)} VLA flow reversal produces structured noise for tactile revision. \textbf{(b)} A Transformer decoder combines tactile-history features and robot state to generate revised actions. \textbf{(c)} Between low-frequency VLA updates, TR performs high-frequency tactile correction by repeatedly decoding the same structured noise with the latest tactile feedback and robot state, executing only the current-step action.}
  \label{fig:tacfrs-structure}
\end{figure}

\paragraph{Generating Structured Noise.}
Flow reversal produces a \emph{structured noise} that retains the
information required to reconstruct the VLA action while depending on
the observation under which the action is generated
(Appendix~\ref{app:obs_struct_noise}).
We therefore use it as the interface between
the frozen VLA and the tactile revision (TR) network, preserving the
VLA's high-level action strategy while allowing tactile feedback to
modify its execution.

At each VLA update, the policy receives visual observations
$\boldsymbol{V}_t$, proprioceptive states $\boldsymbol{S}_t$, a
language instruction $\ell$, and samples
$\boldsymbol{\epsilon}_t\sim\mathcal{N}(\boldsymbol{0},\boldsymbol{I})$.
It first generates an action chunk and then reverses the same
observation-conditioned flow (Fig.~\ref{fig:tacfrs-structure}(a)):
\begin{equation}
\begin{aligned}
    \boldsymbol{a}_t^{\mathrm{VLA}}
    &=
    \mu_\theta(
        \boldsymbol{\epsilon}_t,
        \boldsymbol{V}_t,
        \boldsymbol{S}_t,
        \ell),\\
    \boldsymbol{z}_t
    &\approx
    \mu_\theta^{-1}(
        \boldsymbol{a}_t^{\mathrm{VLA}},
        \boldsymbol{V}_t,
        \boldsymbol{S}_t,
        \ell),
\end{aligned}
\qquad
\boldsymbol{a}_t^{\mathrm{VLA}},
\boldsymbol{z}_t
\in\mathbb{R}^{H\times d}.
\label{eq:vla-forward-reversal}
\end{equation}
Here, $\mu_\theta$ denotes the VLA flow map parameterized by
$\theta$, while $\mu_\theta^{-1}$ denotes its numerical approximation
obtained by reverse integration.
$H$ and $d$ are the action-chunk length and action dimension,
respectively, and $\boldsymbol{z}_t$ is the resulting structured noise.

\paragraph{Tactile Revision Network.} The plug-in TR network is a Transformer-based flow-matching model (Fig.~\ref{fig:tacfrs-structure}(b)) that decodes VLA-derived structured noise using the latest tactile and proprioceptive observations, producing contact-dependent corrections without re-running the VLA: $\boldsymbol{a}_t^{\mathrm{TR}}=\mu_\phi(\boldsymbol{z}_t,\boldsymbol{T}_t,\boldsymbol{S}_t)$, where $\mu_\phi$ is the TR flow map parameterized by $\phi$. For $n$ sensors and a $w$-frame history, $\boldsymbol{T}_t=\{\boldsymbol{T}_i^{(j)}\}_{i=t-w+1,\ldots,t;\,j=1,\ldots,n}$ is mapped to normalized features $\bar{\boldsymbol{e}}_i^{(j)}$ by a pretrained tactile encoder (Appendix~\ref{app:visuotactile_pretraining}). A GRU summarizes each sensor's features into its final hidden state $\boldsymbol{h}_t^{(j)}$. These states are concatenated with MLP-encoded proprioception $\boldsymbol{s}_t$ to condition the Transformer.

\paragraph{Execution Timing.}
TacFRS separates low-frequency VLA planning from high-frequency tactile
revision.
The VLA generates one structured-noise chunk through forward and reverse
integration, and this chunk remains fixed during its execution.
Before each action is sent to the robot, the TR network re-decodes the
same structured noise using the latest tactile history and proprioceptive
state, generates a revised action chunk, and executes only the action
corresponding to the current time step.
This enables high-frequency tactile correction without repeatedly
querying the VLA.

\subsection{Learning Objective and Optimization}
\label{sec:learning-objective}

\paragraph{Training protocol.}
We fine-tune the vision-only VLA, freeze it, and train the TR network
on a smaller demonstration set.
Only the tactile-history encoder, reference/state projections, and
conditional velocity field are optimized; the base VLA and tactile
image encoder remain frozen.

\paragraph{Tactile-adaptive supervision.} TacFRS interpolates between frozen base-policy actions and demonstrations according to tactile deviation from a contact-free reference. For one arm with tactile sensor set $\mathcal S$, a frozen encoder (Appendix~\ref{app:visuotactile_pretraining}) maps the current images $\boldsymbol{T}_t^{(j)}$ and contact-free reference images $\boldsymbol{T}_{\mathrm{ref}}^{(j)}$ to $\ell_2$-normalized features $\bar{\boldsymbol{e}}_t^{(j)}$ and $\bar{\boldsymbol{e}}_{\mathrm{ref}}^{(j)}$. We define the tactile deviation and gate as
\begin{equation}
    s(t)
    =
    \frac{1}{|\mathcal S|}
    \sum_{j\in\mathcal S}
    \left(
        1-
        \bigl(\bar{\boldsymbol{e}}_t^{(j)}\bigr)^\top
        \bar{\boldsymbol{e}}_{\mathrm{ref}}^{(j)}
    \right),
    \qquad
    \alpha(t)
    =
    \sigma\!\left(\frac{s(t)-\tau}{T_g}\right),
    \label{eq:tactile-gate}
\end{equation}
where $\tau$ and $T_g$ control the gate midpoint and sharpness. The supervision target is
\begin{equation}
    \boldsymbol{Y}_t
    =
    \bigl(1-\alpha(t)\bigr)\boldsymbol{a}_t^{\mathrm{VLA}}
    +
    \alpha(t)\boldsymbol{a}_t^{\mathrm{GT}},
    \label{eq:tactile-endpoint}
\end{equation}
where $\boldsymbol{a}_t^{\mathrm{GT}}$ is the aligned demonstration chunk.

The flow-matching loss $\mathcal L_{\mathrm{FM}}$ regresses the TR velocity field to $\boldsymbol{Y}_t-\boldsymbol{z}_t$ along the linear path from $\boldsymbol{z}_t$ to $\boldsymbol{Y}_t$, with $u\sim\mathcal U(0,1)$ and TR condition $\boldsymbol{C}_t$. Since local velocity matching does not guarantee accurate integrated endpoints, we additionally use $\mathcal L_{\mathrm{end}}$ to penalize the difference between $\boldsymbol{Y}_t$ and the action chunk decoded from $\boldsymbol{z}_t$ through $K$ integration steps from $u=0$ to $1$ under the same condition. The final objective is
\begin{equation}
    \mathcal L_{\mathrm{TacFRS}}
    =
    \mathcal L_{\mathrm{FM}}
    +
    \lambda_{\mathrm{end}}\mathcal L_{\mathrm{end}}.
    \label{eq:tacfrs-objective}
\end{equation}

For bimanual tasks, each arm uses its own tactile gate to mix base-policy and demonstration actions; the concatenated targets are jointly generated by one velocity field conditioned on both arms' tactile inputs and states.

\section{Experiments}
\label{sec:experiments}

To evaluate our method, the following questions should be considered:

\begin{enumerate}[
    label=\textbf{Q\arabic*:},
    leftmargin=*,
    labelsep=0.5em,
    nosep,
    topsep=2pt
]
    \item Does TacFRS outperform alternative tactile fusion methods?
    \item Can TacFRS be applied to different VLA models and improve
    their performance?
    \item Can TacFRS use a shared tactile revision module across multiple tasks?
    \item Does TacFRS improve action accuracy at high tactile deviations while preserving VLA predictions at low tactile deviations?
    \item What are the contributions of the tactile information, structured noise
    representation and the loss design?
\end{enumerate}

\begin{figure}
    \centering
    \includegraphics[width=\linewidth]{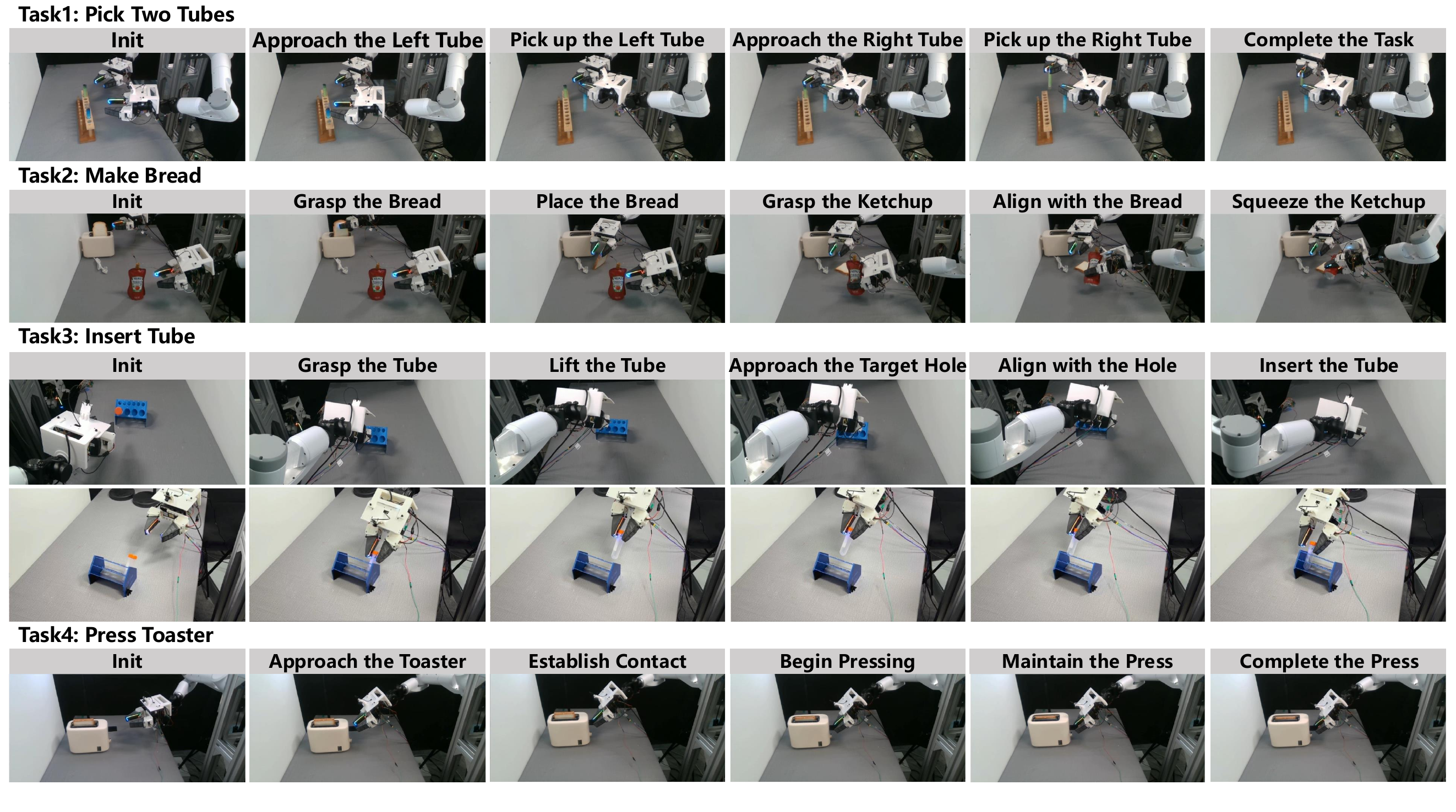}
    \caption{
        Four real-world tasks: bimanual Pick Two Tubes and
        Make Bread, and single-arm Insert Tube and Press Toaster.
    }
    \label{fig:tasks_overview}
\end{figure}

To answer these questions, we design four contact-rich tasks as follows (Figure~\ref{fig:tasks_overview}): \textbf{Pick Two Tubes} (bimanual sequential tube extraction), \textbf{Make Bread} (bimanual bread handling and squeezing a ketchup container above the bread), \textbf{Insert Tube} (single-arm tube extraction and insertion), and \textbf{Press Toaster} (single-arm sustained pressing). Detailed task descriptions and evaluation settings are provided in Appendix~\ref{app:task_details}.

\subsection{Experimental Setup}
\label{sec:exp_setup}

\begin{wrapfigure}{r}{0.5\textwidth}
    \vspace{-10pt}
    \centering
    \includegraphics[width=\linewidth]{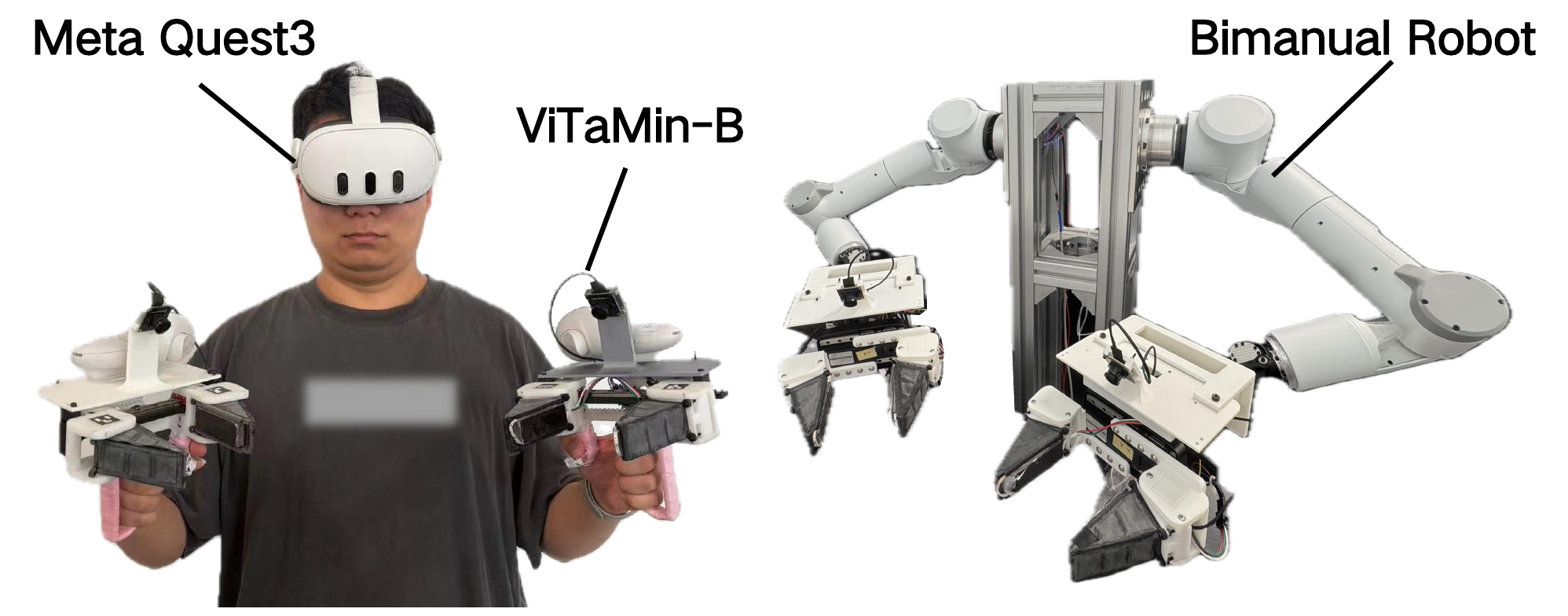}
    \caption{Data collection and robot systems.}
    \label{fig:hardware}
\end{wrapfigure}

\paragraph{Hardware platform.}
We use two seven-degree-of-freedom arms with gripper-mounted tactile sensors as in ViTaMin-B~\citep{li2025vitaminb} and wrist cameras as the sole source of visual observations (Figure~\ref{fig:hardware}).

\paragraph{Data and baselines.}
For policy training, we collect 1,050/1,507/1,211/1,600 UMI demonstrations with tactile observations for Tasks~1--4, respectively. For TR training, we use 300 demonstrations for Tasks~1--4, respectively.
We evaluate SmolVLA and $\pi_{0.5}$ with and without TacFRS, alongside RDP, DECO, and VLA-Touch~\citep{bi2025vlatouch}.
To accommodate our markerless sensors, we replace RDP's marker-based deformation-field input with tactile representations.
We adapt VLA-Touch to the same $\pi_{0.5}$ backbone and use the DeepSeek API for high-level task planning and a tactile-conditioned generative controller for action refinement.

\paragraph{Evaluation protocol.}
All policies execute actions at 30~Hz with a shared
80~Hz low-level controller. SmolVLA and $\pi_{0.5}$ use 50-step action chunks with a nominal update rate of 0.6~Hz. TacFRS with $\pi_{0.5}$ retains this chunk update rate while running TR inference at 30~Hz to revise each action before execution using the latest tactile feedback. Based on the flow inversion solver evaluation in Appendix~\ref{app:additional-material}, we use 15-step SlerpFlow for TacFRS flow reversal. We report success rate and task progress over 20 trials per policy per task with varied object poses. Evaluation lighting and scene layouts differ substantially from data collection.

\subsection{Main Results}
\label{sec:exp_results}

\subsubsection{Comparison with Alternative Tactile Fusion Methods}
\label{sec:exp_fusion}
\suppressfloats[t]

\begin{figure}[!htbp]
    \centering
    \includegraphics[width=\linewidth]{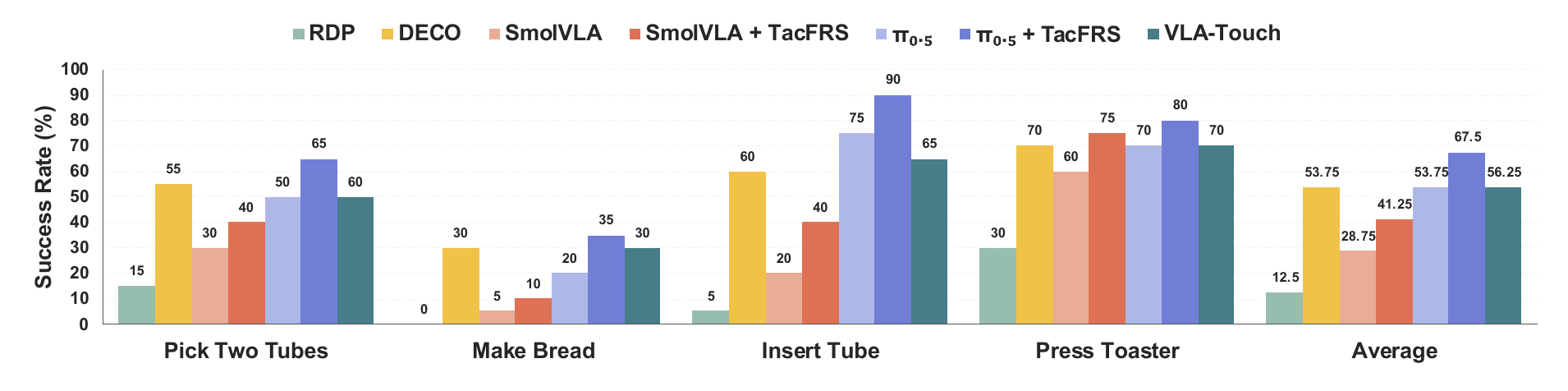}
    \caption{
        Real-world task success rates, with 20 trials per
        policy per task.
    }
    \label{fig:success_rate}
\end{figure}

\paragraph{TacFRS outperforms the evaluated tactile fusion
baselines (Q1).}
Under our evaluation conditions, $\pi_{0.5}$ with TacFRS
achieves the highest observed success rate on all four tasks
(Figure~\ref{fig:success_rate},
averaging 67.50\%, compared with
56.25\% for VLA-Touch,
53.75\% for both DECO and the base policy,
and 12.50\% for RDP.

The RDP implementation does not use a large-scale pretrained
VLA. We hypothesize that its low success partly reflects
sensitivity to the visual domain shift, whereas TacFRS
builds on pretrained VLA predictions and learns
contact-related corrections. DECO couples tactile cross-attention
to action-chunk generation, while TacFRS uses the latest tactile
observations to correct actions between VLA updates.
VLA-Touch improves over the base policy on Pick Two Tubes and Make Bread through tactile-conditioned generative action refinement, while TacFRS achieves higher success rates on all four tasks.

\FloatBarrier
\subsubsection{Cross-Backbone and Cross-Task Applicability}
\label{sec:cross-backbone}
\suppressfloats[t]

\paragraph{TacFRS can improve performance across different
VLA backbones (Q2).}
With separately trained TacFRS modules, both $\pi_{0.5}$
and SmolVLA improve on all four tasks
(Table~\ref{tab:cross-backbone}).
Average success increases from 53.75\% to 67.50\%
for $\pi_{0.5}$ and from 28.75\% to 41.25\% for SmolVLA,
gains of 13.75 and 12.50 percentage points, respectively.

\begin{table}[!htbp]
    \centering
    \setlength{\abovecaptionskip}{4pt}
    \setlength{\belowcaptionskip}{4pt}
    \caption{
        Real-robot success rates across VLA backbones,
        with 20 trials per task.
        Average is the unweighted mean across tasks.
    }
    \label{tab:cross-backbone}
    \small
    \setlength{\tabcolsep}{4pt}
    \renewcommand{\arraystretch}{1.12}
    \begin{tabular*}{\linewidth}
        {@{\extracolsep{\fill}}lccccc@{}}
        \toprule
        Method
            & \shortstack{Pick Two\\Tubes}
            & \shortstack{Make\\Bread}
            & \shortstack{Insert\\Tube}
            & \shortstack{Press\\Toaster}
            & Average \\
        \midrule
        $\pi_{0.5}$
            & 50\% & 20\% & 75\% & 70\% & 53.75\% \\
        $\boldsymbol{\pi}_{0.5}$ \textbf{+ TacFRS}
            & \textbf{65\%}
            & \textbf{35\%}
            & \textbf{90\%}
            & \textbf{80\%}
            & \textbf{67.50\%} \\
        SmolVLA
            & 30\% & 5\% & 20\% & 60\% & 28.75\% \\
        \textbf{SmolVLA + TacFRS}
            & \textbf{40\%}
            & \textbf{10\%}
            & \textbf{40\%}
            & \textbf{75\%}
            & \textbf{41.25\%} \\
        \bottomrule
    \end{tabular*}
\end{table}

Qualitative improvements include more stable grasping,
pose adjustments after contact during insertion, and
improved contact maintenance during pressing.
Make Bread remains challenging (35\% and 10\% success for
the two augmented backbones, respectively): local contact
improvements alone do not ensure full-task completion.
Task-wise failure and correction analyses appear in
Appendix~\ref{app:task-wise-analysis}.

\paragraph{Cross-task evaluation of a shared tactile revision module (Q3).}
We jointly trained a single tactile revision module on 1,200 demonstrations, with 300 from each of the four tasks, matching the per-task demonstration count used for task-specific training. Each task retained its own frozen $\pi_{0.5}$ policy. The shared module used a common 20-dimensional bimanual action representation, masking the inactive arm’s action dimensions and tactile inputs for single-arm tasks. We evaluated the same checkpoint on all four tasks, with 20 real-robot trials per task. As shown in Table 2, the shared module achieved a slightly higher average success rate than the frozen policies alone and underperformed task-specific TacFRS on all four tasks. 
\par

\begin{table}[t]
  \centering
  \small
  \setlength{\tabcolsep}{4pt}
  \renewcommand{\arraystretch}{1.1}
  \caption{Real-robot success rates (\%) with task-specific and jointly
  trained tactile revision modules. The joint module is trained on all
  four tasks. Each reported result uses 20 trials.
  Average is the unweighted mean across the four tasks.}
  \label{tab:shared-tactile-revision}
  \begin{tabular*}{\linewidth}{@{\extracolsep{\fill}}lccccc@{}}
    \toprule
    Method
    & \shortstack{Pick Two\\Tubes}
    & \shortstack{Make\\Bread}
    & \shortstack{Insert\\Tube}
    & \shortstack{Press\\Toaster}
    & Average \\
    \midrule
    $\pi_{0.5}$
    & 50\% & 20\% & 75\% & 70\% & 53.75\% \\
    $\pi_{0.5}$ + TacFRS (task-specific)
    & \textbf{65\%} & \textbf{35\%}
    & \textbf{90\%} & \textbf{80\%} & \textbf{67.50\%} \\
    $\pi_{0.5}$ + TacFRS (joint, four tasks)
    & 60\% & 25\% & 65\% & 70\% & 55.00\% \\
    \bottomrule
  \end{tabular*}
\end{table}

\subsubsection{Training and Action Behavior Analysis}
\label{sec:task4-training-analysis}
\suppressfloats[t]

\begin{figure}[!htbp]
    \centering
    \includegraphics[width=\linewidth]{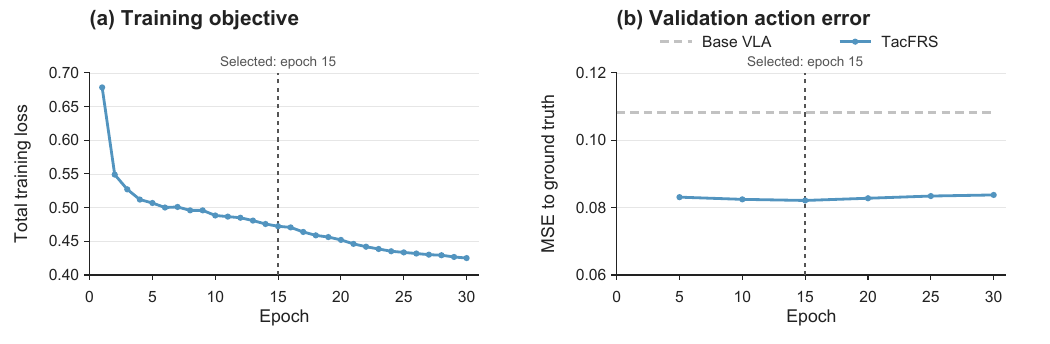}
    \caption{
        Single-arm Task~4:
        (a) training loss and
        (b) validation action MSE against ground truth.
        Dashed lines mark the selected epoch-15 checkpoint.
    }
    \label{fig:task4-training}
\end{figure}

\paragraph{Gate-dependent action correction (Q4).}
On single-arm Task~4, TacFRS achieves lower normalized validation action MSE than the frozen VLA at every evaluated epoch, suggesting that it learns effective action corrections not captured by the frozen base policy (Figure~\ref{fig:task4-training}).

\begin{figure}[!htbp]
    \centering
    \includegraphics[width=\linewidth]{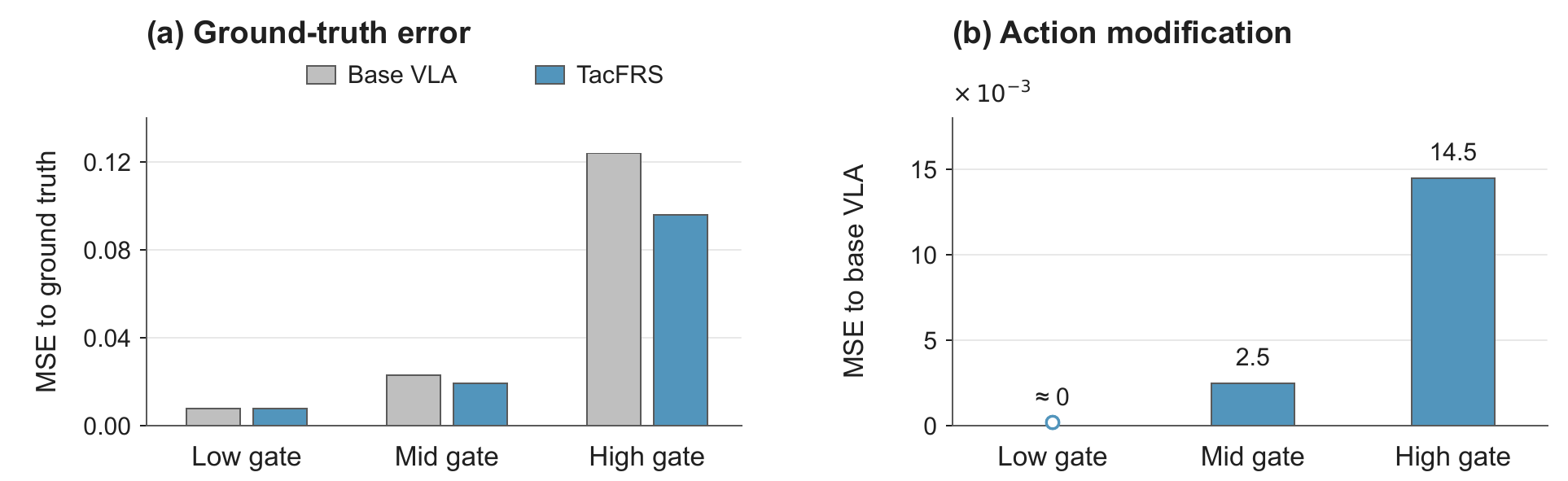}
    \caption{
        Task~4 validation results at epoch~15 by gate weight:
        (a) mean ground-truth MSE and
        (b) mean squared difference from base-VLA actions.
        Panel scales differ; (b) uses a $10^{-3}$ factor.
    }
    \label{fig:task4-gate-behavior}
\end{figure}

Gate-wise analysis at epoch~15 (Figure~\ref{fig:task4-gate-behavior}) shows negligible changes to base actions and nearly unchanged ground-truth MSE at low gate weights. At high weights, the mean squared action difference is approximately 0.0145, while ground-truth MSE decreases from 0.124 to 0.096. These results suggest preservation of low-gate base actions and beneficial high-gate corrections on average.

\begin{figure}[t]
    \centering
    \includegraphics[width=\linewidth]{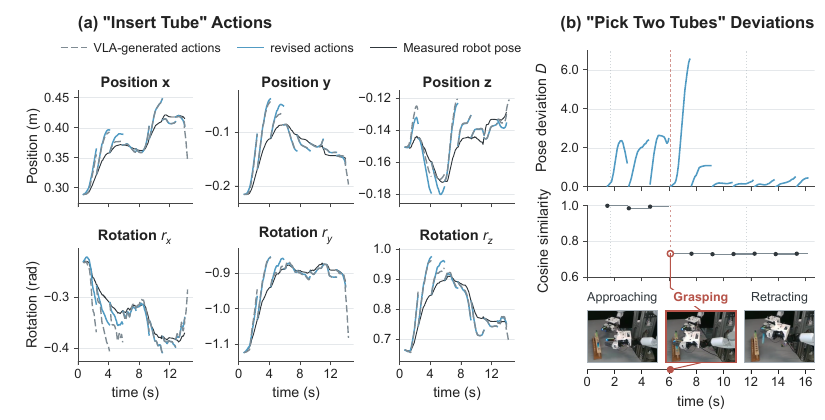}
    \caption{Action revision analysis. (a) VLA-generated actions (dashed gray), revised actions (solid blue), and measured robot pose (black). Each gray or blue segment corresponds to one action chunk. Positions are reconstructed by accumulating commanded increments from the measured position at the start of each chunk. (b) Left-hand pose deviation $D$ and tactile-token cosine similarity to the contact-free reference. Each blue segment corresponds to one action chunk.}
    \label{fig:action_analysis}
\end{figure}

\paragraph{Analysis of action revisions (Q4).} To illustrate TacFRS's action revisions, we plot trajectories from an \emph{Insert Tube} rollout in Figure~\ref{fig:action_analysis}(a). The two command traces mostly overlap, with only occasional deviations, suggesting that tactile corrections are effectively confined to a neighborhood of the original VLA plan.

Since the tactile gate reflects deviation from a contact-free reference rather than the need for correction, we examine whether tactile deviation causes the TR network to revise actions unnecessarily. We define the pose deviation between VLA-generated and revised actions as
\begin{equation}
    D = \sqrt{\left(\frac{\lVert p_{\mathrm{revised}} - p_{\mathrm{VLA}} \rVert_2}{10\,\mathrm{mm}}\right)^2 + \left(\frac{\operatorname{angle}\left(R_{\mathrm{VLA}}^\top R_{\mathrm{revised}}\right)}{10^\circ}\right)^2},
    \label{eq:pose_deviation}
\end{equation}
where $p$ denotes position, $R$ denotes a rotation matrix, and $\operatorname{angle}(\cdot)$ returns the rotation angle. Figure~\ref{fig:action_analysis}(b) compares $D$ with tactile-feature cosine similarity to the contact-free reference during \emph{Pick Two Tubes}. Grasping and tube extraction coincide with a sharp similarity drop and a peak pose correction of $D=6.55$ (63.40 mm translation, $16.27^\circ$ rotation). During stable grasping, the corresponding means over action chunks are 0.31, 2.43 mm, and $1.61^\circ$. These results suggest that TacFRS considers the VLA's intended motion when revising actions, allowing different corrections under similar tactile deviations.
\par

\subsubsection{Ablation Studies}
\label{sec:exp_ablation}

Both the structured-noise and loss ablation studies
use the $\pi_{0.5}$ backbone.

\paragraph{Tactile Information Ablation (Q5).}
\begingroup
\noindent To verify that tactile information contributes to action correction, we compared TacFRS with a baseline that uses the same architecture and loss function but receives no tactile input in its TR network. Experiments were conducted on \emph{Pick Two Tubes} and \emph{Insert Tube}, and the baseline achieved a 0\% success rate on both tasks. The network learned almost no effective actions. In most trials, the robot arm remained stationary; in a few cases, it moved forward briefly and then closed the gripper. These results indicate that, under the current loss design and with proprioceptive state as the only conditioning input, reintegrating from structured noise is insufficient to correct or reconstruct actions on the evaluated tasks.
\par

\paragraph{Structured Noise Ablation (Q5).}
\begingroup
To demonstrate the necessity of using structured noise as the interface between the VLA model and the TR network, we compare TacFRS with a baseline that uses the same flow-matching TR architecture but initializes the flow from random noise and conditions it on VLA-predicted actions. Over 20 trials per task, the baseline achieves only 25\% and 5\% success on \emph{Insert Tube} and \emph{Pick Two Tubes}, respectively, compared with 90\% and 65\% for TacFRS.\par

A possible explanation is that these inputs provide insufficient context to distinguish the corrections required under different scene conditions.
In contrast, TacFRS uses observation-conditioned flow inversion to obtain structured noise carrying both action- and vision-related information (Appendix~\ref{app:obs_struct_noise}), providing the tactile-conditioned decoder with visual context for context-dependent corrections.

\paragraph{Loss Ablation (Q5).}
On Task~3, we compare the full objective with three ablations:
(1) removing the endpoint reconstruction loss;
(2) replacing tactile-adaptive supervision with ground-truth
(GT) targets only; and
(3) replacing the adaptive gate with a constant equal to its
mean over the training set.
The full objective yields the lowest MSE to base-VLA predictions at low gate weights and to GT actions at high weights (Figure~\ref{fig:loss-ablation}), suggesting that endpoint reconstruction and tactile-adaptive supervision help balance base-policy preservation and tactile-dependent correction. Table~\ref{tab:loss-ablation} reports the corresponding
real-world success rates on \emph{Insert Tube}.

\begin{table}[!htbp]
  \centering
  \small
  \renewcommand{\arraystretch}{1.10}
  \caption{Real-robot success rates on \emph{Insert Tube} using the $\pi_{0.5}$ backbone, comparing the full TacFRS training objective with its loss ablations. Success denotes full-task completion.}
  \label{tab:loss-ablation}

  \begin{tabular*}{0.85\linewidth}
    {@{\extracolsep{\fill}}lc@{}}
    \toprule
    Variant & Success rate (\%) \\
    \midrule
    \textbf{TacFRS (full)} & 90\% \\
    w/o Endpoint Reconstruction & 40\% \\
    w/o Tactile Gate (GT only) & 50\% \\
    Constant Tactile Gate & 65\% \\
    \bottomrule
  \end{tabular*}
\end{table}

\begin{figure}[!htbp]
    \centering
    \includegraphics[width=\linewidth]{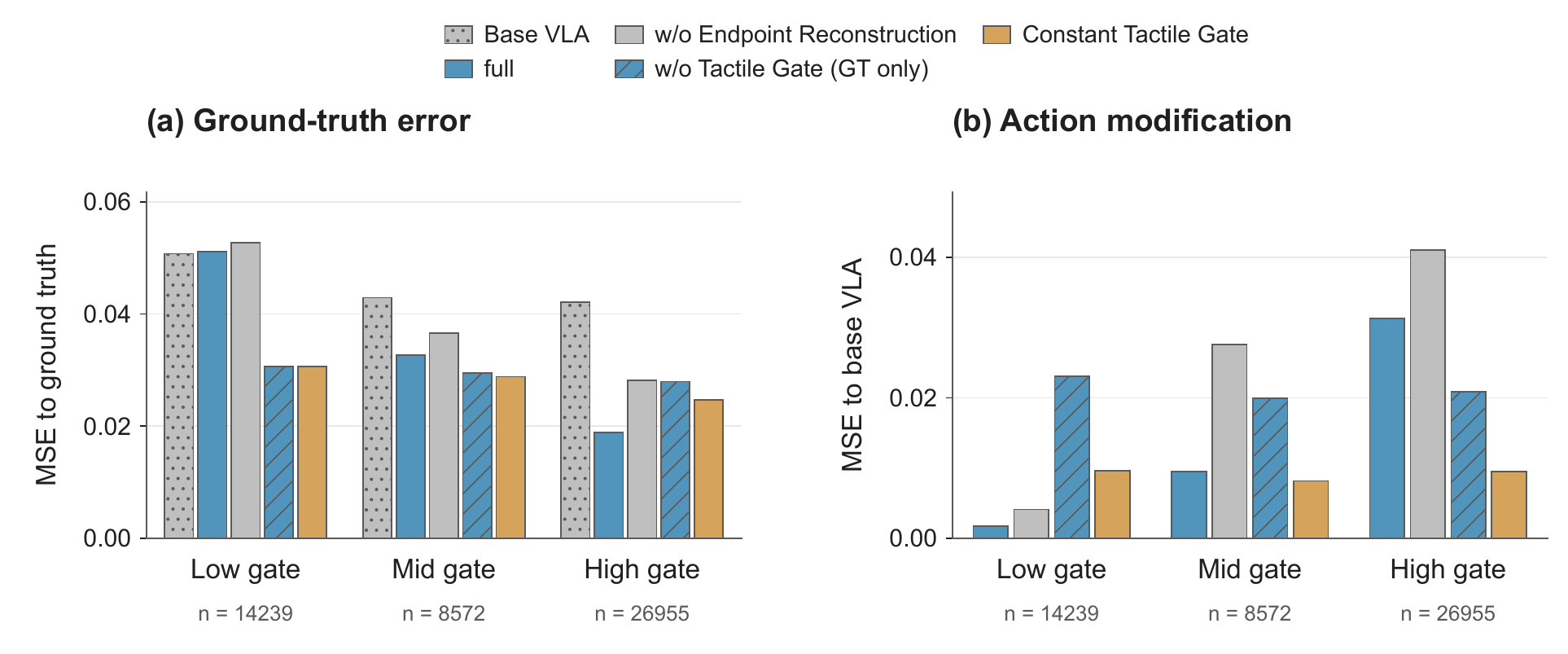}
    \caption{
        Loss ablations on Task~3: action MSE relative to
        GT and base-VLA predictions across low-, medium-,
        and high-gate groups.
    }
    \label{fig:loss-ablation}
\end{figure}

\section{Conclusion}
\label{sec:conclusion}

We presented TacFRS, a plug-in framework for high-frequency tactile
correction of frozen VLAs through finite-step flow reversal and
independent tactile decoding of observation-conditioned structured noise.
Tactile-gated supervision and endpoint reconstruction balance
base-policy preservation and expert-guided correction.
Across four real-world single-arm and bimanual tasks, TacFRS improves
both backbones on every task, with average success gains of
13.75 and 12.50 percentage points for $\pi_{0.5}$ and SmolVLA, respectively.

\paragraph{Limitations.}
TacFRS requires flow-based backbones and adds reverse-integration overhead.
Transfer to unseen tasks, embodiments, and sensors remains untested.
The tactile gate measures contact deviation rather than correction
necessity, and local corrections do not guarantee long-horizon success.

\section*{AI Use Statement}
We used large language models to assist with language editing and organization of the manuscript and responses to reviewers, checking consistency in methodological descriptions and reported results, and providing feedback on the presentation and interpretation of experimental findings. The authors retain responsibility for verifying AI-assisted content against the underlying methodology and experimental records and for all final research and editorial decisions. The authors take full responsibility for the accuracy, originality, and integrity of this work, including all content prepared with AI assistance.

\bibliographystyle{iclr2027_conference}
\bibliography{references}

\clearpage
\appendix

\begingroup
\setlength{\parindent}{0pt}
\setlength{\parskip}{0.5em}

\textbf{Appendix~\ref{app:task_details}.}
We provide detailed descriptions of the four real-world manipulation tasks, including task procedures, contact-related challenges, and evaluation settings.

\textbf{Appendix~\ref{app:task-wise-analysis}.} We provide a task-wise analysis of real-robot failure modes and the observed corrections with TacFRS.

\textbf{Appendix~\ref{app:additional-material}.}
We compare flow inversion solvers in terms of noise recovery
consistency, offline computational cost, and downstream action
reconstruction to motivate our inversion configuration.

\textbf{Appendix~\ref{app:hyperparameters}.}
We summarize the training hyperparameters and deployment
configurations of the VLA backbones and the DECO and RDP baselines.

\textbf{Appendix~\ref{app:visuotactile_pretraining}.}
We describe our visuotactile representation pretraining framework,
including temporal tactile encoding, contrastive learning extensions,
the training protocol, and cross-modal retrieval results.
\par
\endgroup

\section{Task Details and Evaluation Settings}
\label{app:task_details}

We describe the task procedures, contact-related challenges,
and evaluation settings for the four tasks shown in
Figure~\ref{fig:tasks_overview}.

\paragraph{Pick Two Tubes (bimanual).}
The left and right arms sequentially grasp and extract
their respective target tubes from a tube rack.
This task requires stable grasping and extraction within
a confined space, testing the policy's response to changes
in grasp and contact conditions during extraction.
During evaluation, we vary the positions of the rack and
target tubes to assess performance across spatial layouts.

\paragraph{Make Bread (bimanual).}
The right arm removes a slice of bread from a toaster and
places it on the table. The left arm then grasps a ketchup container, positions it above the bread, and completes a squeezing motion.The task involves grasping a deformable object, manipulating
a condiment container, and coordinating sequential subtasks
across the two arms.
During evaluation, we vary the positions of the ketchup
container and bread.

\paragraph{Insert Tube (single-arm).}
The right arm extracts a target tube from a rack and inserts
it into another designated slot.
Successful execution requires aligning the tube with the
target slot and adjusting actions in response to contact
during extraction and insertion, including unintended
contact caused by misalignment.
During evaluation, we translate and rotate the rack to
assess insertion performance across object poses.

\paragraph{Press Toaster (single-arm).}
The right arm locates the toaster's target pressing surface
and applies sustained pressure.
This task tests contact localization and the policy's
response to slip or contact displacement during sustained
pressing.
During evaluation, we vary the toaster's position along
the front--back direction.
\raggedbottom

\section{Stage-wise Real-Robot Performance and Failure Analysis}
\label{app:task-wise-analysis}
\raggedbottom

This appendix complements Section~\ref{sec:cross-backbone} with measured stage-wise performance for seven methods and a task-wise analysis of representative $\pi_{0.5}$ rollouts. Section~\ref{app:stage-wise-success} defines the cumulative stage-completion metric and reports the measured results. The subsequent case figures compare vision-only failures (top) with TacFRS rollouts (bottom), with frames ordered chronologically within each row. These selected examples illustrate observed behaviors rather than failure frequencies.

\subsection{Stage-wise Success Rates}
\label{app:stage-wise-success}

We organize the real-robot evaluation by the ordered task stages defined below. Tables~\ref{tab:stage-pick-two-tubes}--\ref{tab:stage-press-toaster} report measured cumulative stage-completion rates for RDP, DECO, SmolVLA, SmolVLA + TacFRS,$\pi_{0.5}$, VLA-Touch ($\pi_{0.5}$),and $\pi_{0.5}$ + TacFRS using 20 trials per method per task.

\paragraph{Metric and counting protocol.}
For method $m$ and stage $k$, we report the cumulative
stage-completion rate
\[
  C_{m,k} = \frac{n_{m,k}}{N_m}\times 100\%,
  \qquad N_m=20,
\]
where $n_{m,k}$ is the number of trials that complete all
stages up to and including stage $k$. The denominator
includes all 20 trials for the method on the task,
including trials that never reach stage $k$. Thus,
$C_{m,k}$ is non-increasing across stages and is not
conditioned on reaching stage $k$. The final column reports the full-task success rate for each method on that task, as also reported in Figure~5
and, for the VLA methods, Table~1.

\begingroup
\setlength{\floatsep}{8pt}
\setlength{\textfloatsep}{8pt}
\setlength{\intextsep}{6pt}
\makeatletter
\setlength{\@fptop}{0pt}
\setlength{\@fpsep}{8pt}
\setlength{\@fpbot}{0pt plus 1fil}
\makeatother

\paragraph{Pick Two Tubes.}
The stages are approach to the left tube, grasp and extraction of the left tube, approach to the right tube, and grasp and extraction of the right tube. Full-task success requires both target tubes to be extracted from the rack and retained in their respective grippers at the end of the trial.

\begin{table}[H]
  \centering
  \small
  \setlength{\tabcolsep}{3pt}
  \renewcommand{\arraystretch}{1.10}
  \setlength{\abovecaptionskip}{4pt}
  \setlength{\belowcaptionskip}{4pt}
  \caption{Pick Two Tubes: measured cumulative stage-completion rates (\%) over 20 trials per method. The final column denotes full-task success.}
  \label{tab:stage-pick-two-tubes}
  \begin{tabular*}{\linewidth}{@{\extracolsep{\fill}}lcccc@{}}
    \toprule
    Method & \shortstack{Approach\\left tube} & \shortstack{Grasp and lift\\left tube} & \shortstack{Approach\\right tube} & \shortstack{Grasp and lift\\right tube} \\
    \midrule
    RDP & 70\% & 55\% & 20\% & 15\% \\
    DECO & 95\% & 90\% & 65\% & 55\% \\
    \addlinespace[3pt]
    SmolVLA & 75\% & 65\% & 50\% & 30\% \\
    \textbf{SmolVLA + TacFRS} & 80\% & 80\% & 50\% & 40\% \\
    \addlinespace[3pt]
    $\pi_{0.5}$ & 80\% & 65\% & 60\% & 50\% \\
    \textcolor{black}{VLA-Touch ($\pi_{0.5}$)} & \textcolor{black}{80\%} & \textcolor{black}{80\%} & \textcolor{black}{70\%} & \textcolor{black}{60\%} \\
    $\boldsymbol{\pi}_{0.5}$ \textbf{+ TacFRS} & 90\% & 90\% & 70\% & 65\% \\
    \bottomrule
  \end{tabular*}
\end{table}

\paragraph{Make Bread.}
The four stages are grasping the bread, placing it, grasping the ketchup container, and completing the squeezing motion above the bread. Grasping is assessed by secure object acquisition, rather than gripper closure alone. Full-task success requires the bread to be placed on the table and the ketchup container to be positioned above the bread, where the squeezing motion is completed. Actual ketchup deposition on the bread is not required.

\begin{table}[H]
  \centering
  \small
  \setlength{\tabcolsep}{3pt}
  \renewcommand{\arraystretch}{1.10}
  \setlength{\abovecaptionskip}{4pt}
  \setlength{\belowcaptionskip}{4pt}
  \caption{Make Bread: measured cumulative stage-completion rates (\%) over 20 trials per method. The final column denotes full-task success.}
  \label{tab:stage-make-bread}
  \begin{tabular*}{\linewidth}{@{\extracolsep{\fill}}lcccc@{}}
    \toprule
    Method & \shortstack{Grasp\\bread} & \shortstack{Place\\bread} & \shortstack{Grasp\\ketchup} &  \shortstack{Apply\\ketchup} \\
    \midrule
    RDP & 25\% & 10\% & 0\% & 0\%  \\
    DECO & 100\% & 75\% & 30\% & 30\%  \\
    \addlinespace[3pt]
    SmolVLA & 55\% & 40\% & 20\% & 5\%  \\
    \textbf{SmolVLA + TacFRS} & 70\% & 60\% & 25\% & 10\%  \\
    \addlinespace[3pt]
    $\pi_{0.5}$ & 95\% & 80\% & 35\% & 20\%  \\
    \textcolor{black}{VLA-Touch ($\pi_{0.5}$)} & \textcolor{black}{95\%} & \textcolor{black}{80\%} & \textcolor{black}{40\%} & \textcolor{black}{30\%} \\
    $\boldsymbol{\pi}_{0.5}$ \textbf{+ TacFRS} & 100\% & 100\% & 50\% & 35\% \\
    \bottomrule
  \end{tabular*}
\end{table}

\paragraph{Insert Tube.}
The five stages are grasping the tube, lifting it clear of the source rack, approaching the target hole, aligning the tube with the hole, and completing insertion. Full-task success requires the tube to be inserted into the designated target slot; contact with the hole entrance alone does not establish complete insertion.

\begin{table}[H]
  \centering
  \small
  \setlength{\tabcolsep}{3pt}
  \renewcommand{\arraystretch}{1.10}
  \setlength{\abovecaptionskip}{4pt}
  \setlength{\belowcaptionskip}{4pt}
  \caption{Insert Tube: measured cumulative stage-completion rates (\%) over 20 trials per method. The final column denotes full-task success.}
  \label{tab:stage-insert-tube}
  \begin{tabular*}{\linewidth}{@{\extracolsep{\fill}}lccccc@{}}
    \toprule
    Method & \shortstack{Grasp\\tube} & \shortstack{Lift\\tube} & \shortstack{Approach\\target hole} & \shortstack{Align with\\hole} & \shortstack{Insert\\tube} \\
    \midrule
    RDP & 35\% & 20\% & 10\% & 5\% & 5\% \\
    DECO & 100\% & 100\% & 85\% & 80\% & 60\% \\
    SmolVLA & 80\% & 70\% & 65\% & 50\% & 20\% \\
    \textbf{SmolVLA + TacFRS} & 80\% & 75\% & 75\% & 55\% & 40\% \\
    \addlinespace[3pt]
    $\pi_{0.5}$ & 100\% & 95\% & 95\% & 80\% & 75\% \\
    \textcolor{black}{VLA-Touch ($\pi_{0.5}$)} & \textcolor{black}{95\%} & \textcolor{black}{85\%} & \textcolor{black}{80\%} & \textcolor{black}{80\%} & \textcolor{black}{65\%} \\
    $\boldsymbol{\pi}_{0.5}$ \textbf{+ TacFRS} & 100\% & 100\% & 100\% & 90\% & 90\% \\
    \bottomrule
  \end{tabular*}
\end{table}

\paragraph{Press Toaster.}
The four stages are approaching the toaster, establishing contact, pressing down while maintaining effective contact, and completing the press. Full-task success requires the target component to reach its fully depressed position.

\begin{table}[H]
  \centering
  \small
  \setlength{\tabcolsep}{3pt}
  \renewcommand{\arraystretch}{1.10}
  \setlength{\abovecaptionskip}{4pt}
  \setlength{\belowcaptionskip}{4pt}
  \caption{Press Toaster: measured cumulative stage-completion rates (\%) over 20 trials per method. The final column denotes full-task success.}
  \label{tab:stage-press-toaster}
  \begin{tabular*}{\linewidth}{@{\extracolsep{\fill}}lcccc@{}}
    \toprule
    Method & \shortstack{Approach\\toaster} & \shortstack{Establish\\contact} & \shortstack{Press\\down}  & \shortstack{Complete\\the press} \\
    \midrule
    RDP & 100\% & 55\% & 45\% & 30\%  \\
    DECO & 100\% & 90\% & 85\% & 70\% \\
    \addlinespace[3pt]
    SmolVLA & 100\% & 90\% & 70\% & 60\%  \\
    \textbf{SmolVLA + TacFRS} & 100\% & 95\% & 80\% & 75\%  \\
    \addlinespace[3pt]
    $\pi_{0.5}$ & 100\% & 95\% & 80\% & 70\%  \\
    \textcolor{black}{VLA-Touch ($\pi_{0.5}$)} & \textcolor{black}{100\%} & \textcolor{black}{95\%} & \textcolor{black}{80\%} & \textcolor{black}{70\%} \\
    $\boldsymbol{\pi}_{0.5}$ \textbf{+ TacFRS} & 100\% & 95\% & 85\% & 80\% \\
    \bottomrule
  \end{tabular*}
\end{table}

\FloatBarrier
\endgroup

\subsection{Pick Two Tubes}
\label{app:pick-two-tubes}
\suppressfloats[t]

\paragraph{Vision-only failures.}
Figure~\ref{fig:app-pick-two-tubes} shows a representative failure of the vision-only $\pi_{0.5}$ policy during left-hand tube extraction. The gripper reaches the tube's grasping position but does not close sufficiently to secure it. As the gripper moves upward, the tube slips from its grasp and remains in the rack. This case illustrates a failure in grasp establishment during the transition to extraction, despite successful initial positioning.

\paragraph{Observed changes with TacFRS.}
In the TacFRS rollout, the gripper closes around the tube and maintains its grasp as it moves upward, successfully extracting the tube from the rack. The contrast is consistent with tactile feedback helping establish and maintain a secure grasp during extraction. The sequence demonstrates successful extraction of the target tube, rather than completion of the entire two-tube task.

\begin{figure}[!htbp]
  \centering
  \setlength{\abovecaptionskip}{4pt}
  \setlength{\belowcaptionskip}{0pt}
  \includegraphics[width=\linewidth,trim=16bp 40bp 16bp 10bp,clip]{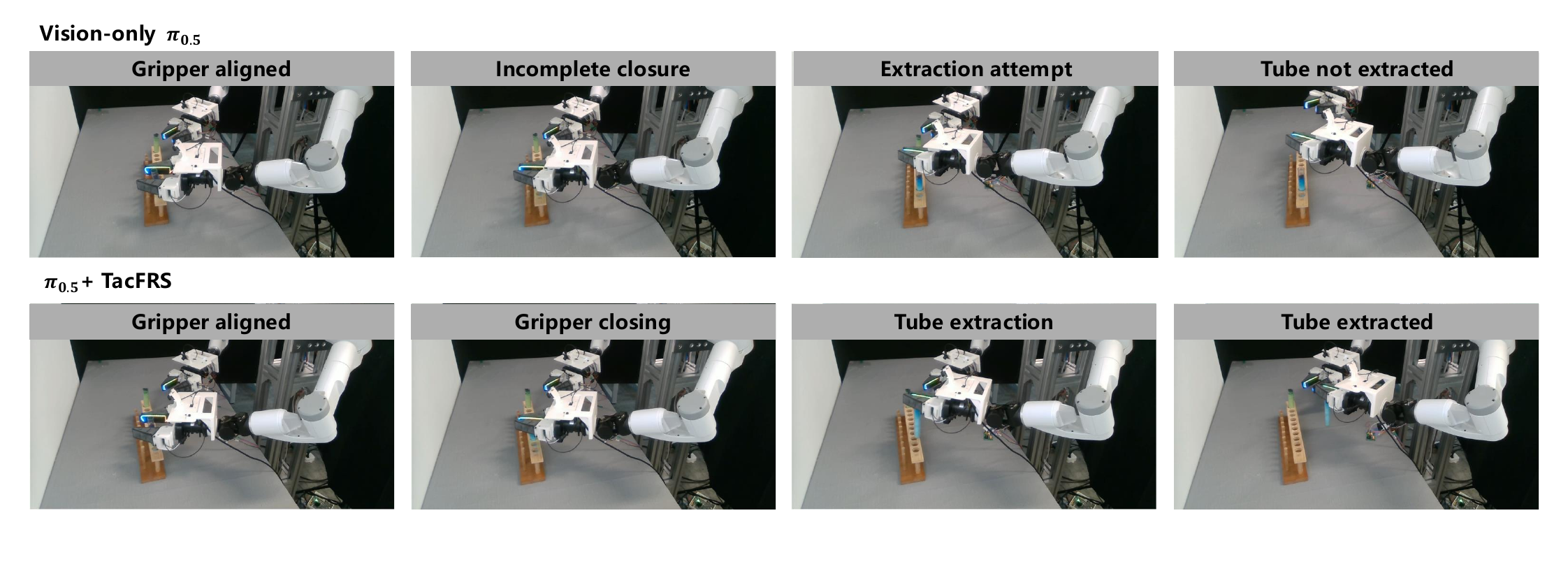}
  \caption{Tube extraction with $\pi_{0.5}$. Top: the vision-only gripper reaches the target but closes incompletely; the tube slips during the extraction attempt and remains in the rack. Bottom: with TacFRS, the gripper maintains its grasp and extracts the tube. Frames run chronologically from left to right within each rollout.}
  \label{fig:app-pick-two-tubes}
\end{figure}
\FloatBarrier

\subsection{Make Bread}
\label{app:make-bread}
\suppressfloats[t]

\paragraph{Vision-only failures.}
Figure~\ref{fig:app-make-bread} focuses on the left-hand grasp of the ketchup container in Make Bread. The vision-only $\pi_{0.5}$ policy reaches the container but closes the gripper incompletely. During the lifting attempt, it fails to maintain a secure grasp; the container slips and falls onto the table. The failure therefore concerns grasp retention during lifting, rather than simply reaching the object.

\paragraph{Observed changes with TacFRS.}
With TacFRS, the gripper closes around the container and retains it during lifting and subsequent movement toward the bread. This sequence illustrates improved grasp establishment and retention, but does not by itself demonstrate completion of the squeezing motion above the bread application or the full bimanual task. Full-task success with TacFRS remains $35\%$ for $\pi_{0.5}$ and $10\%$ for SmolVLA (Table~\ref{tab:cross-backbone}); reliable execution of the remaining stages is still required.

\begin{figure}[!htbp]
  \centering
  \setlength{\abovecaptionskip}{4pt}
  \setlength{\belowcaptionskip}{0pt}
  \includegraphics[width=\linewidth,trim=12bp 24bp 12bp 0bp,clip]{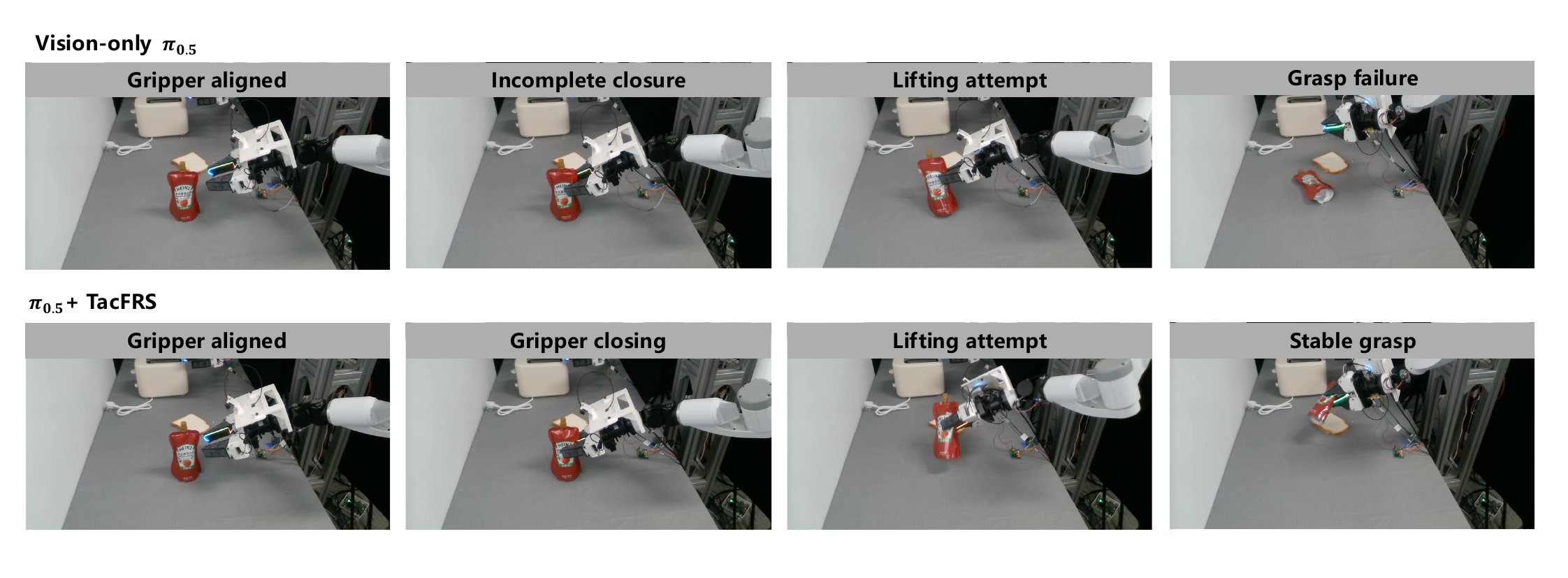}
  \caption{Ketchup-container grasping in Make Bread with $\pi_{0.5}$. Top: incomplete closure leads to loss of the container during lifting. Bottom: with TacFRS, the container is lifted and remains held during subsequent movement. The endpoint depicts local grasp success, not full-task completion. Frames progress from left to right.}
  \label{fig:app-make-bread}
\end{figure}
\FloatBarrier

\subsection{Insert Tube}
\label{app:insert-tube}
\suppressfloats[t]

\paragraph{Vision-only failures.}
Figure~\ref{fig:app-insert-tube} shows an insertion failure after contact with the rack. The vision-only $\pi_{0.5}$ policy brings the tube toward the target hole, but the tube contacts the rack and remains misaligned during the insertion attempt. The tube is not seated in the target hole and ends outside the rack. Unlike the grasping failures above, this case requires correcting the tube--hole configuration after contact.

\paragraph{Observed changes with TacFRS.}
The TacFRS sequence also includes rack contact, followed by an adjustment of the tube pose before insertion is completed. The contrast is consistent with tactile feedback supporting correction of residual misalignment during contact-constrained motion. The frames illustrate the observed pose adjustment and insertion outcome; they do not establish which tactile feature triggered the correction.

\begin{figure}[!htbp]
  \centering
  \setlength{\abovecaptionskip}{4pt}
  \setlength{\belowcaptionskip}{0pt}
  \includegraphics[width=\linewidth,trim=12bp 24bp 12bp 0bp,clip]{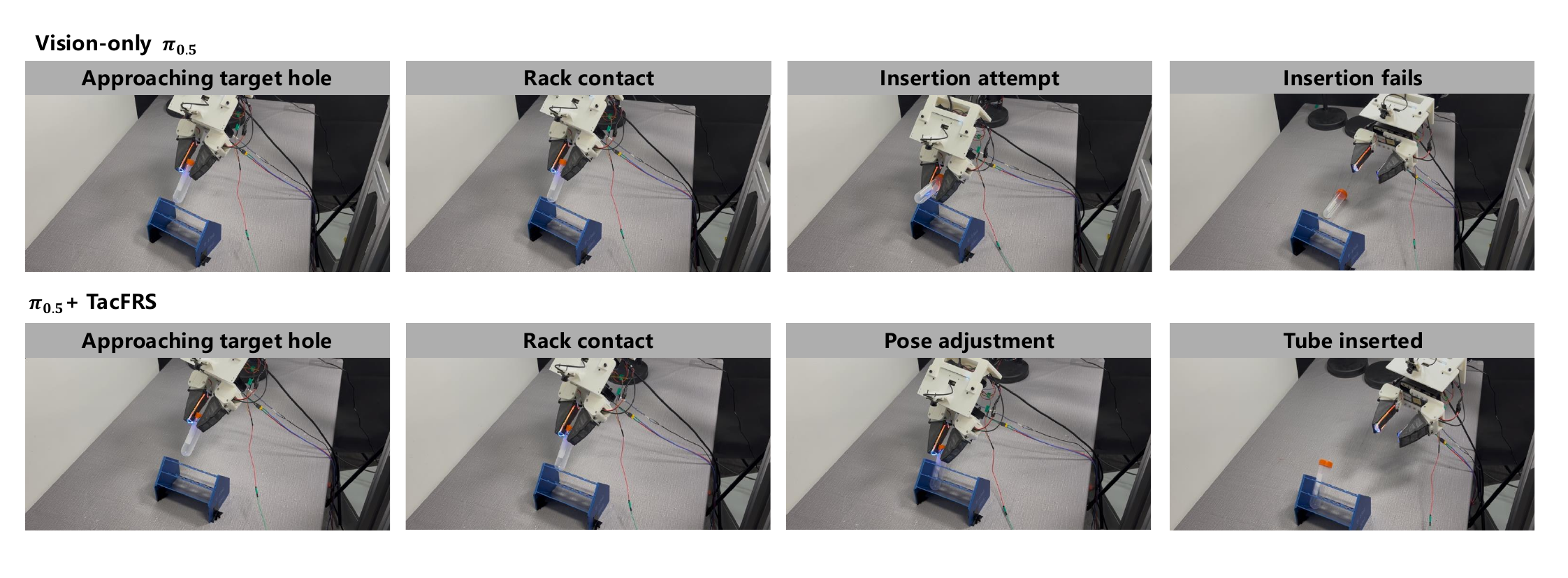}
  \caption{Tube insertion with $\pi_{0.5}$. Top: the tube contacts the rack and the subsequent insertion attempt fails, leaving it outside the rack. Bottom: with TacFRS, rack contact is followed by pose adjustment and successful insertion. Frames progress from left to right.}
  \label{fig:app-insert-tube}
\end{figure}
\FloatBarrier

\begin{samepage}
\subsection{Press Toaster}
\label{app:press-toaster}
\suppressfloats[t]

\paragraph{Vision-only failures.}
Figure~\ref{fig:app-press-toaster} illustrates a failure during pressing despite reaching the target component. The vision-only $\pi_{0.5}$ policy closes the gripper insufficiently, and contact slips during the downward motion. The press remains incomplete. Successful initial positioning is therefore insufficient when contact cannot be maintained throughout the pressing motion.

\paragraph{Observed changes with TacFRS.}
With TacFRS, the gripper closes and sustains contact during pressing, allowing the target component to reach its depressed position. The observed improvement concerns maintaining contact throughout the downward motion. It complements the grasp-retention and insertion-pose corrections illustrated by the preceding tasks.
\par
\end{samepage}

\begin{figure}[!htbp]
  \centering
  \setlength{\abovecaptionskip}{4pt}
  \setlength{\belowcaptionskip}{0pt}
  \includegraphics[width=\linewidth,trim=12bp 24bp 12bp 0bp,clip]{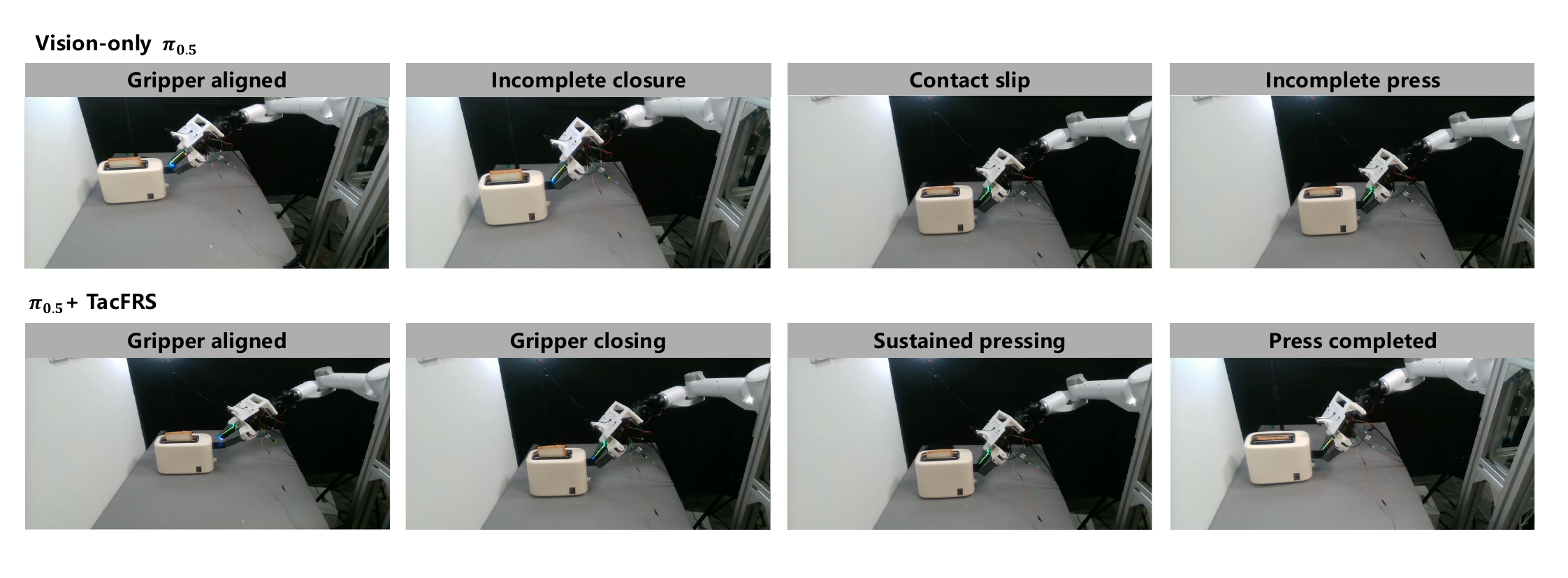}
  \caption{Toaster pressing with $\pi_{0.5}$. Top: incomplete gripper closure is followed by contact slip and an incomplete press. Bottom: with TacFRS, the gripper maintains contact during sustained pressing and completes the press. Frames progress from left to right.}
  \label{fig:app-press-toaster}
\end{figure}
\FloatBarrier

\section{Selection and Evaluation of Flow Inversion Solvers}
\label{app:additional-material}

\noindent\textbf{Supplementary question 1: Which flow inversion
solver is best suited to our framework?}

Reverse integration is a key step in constructing structured-noise
action representations in our framework.
We compare Euler, FireFlow, and SlerpFlow in terms of noise
recovery consistency, offline computational efficiency, and
downstream action reconstruction quality to select the
default inversion configuration.

\subsection{Evaluation Protocol}
\label{app:inversion_protocol}

We evaluate flow reversal using noise recovery consistency and
offline computational efficiency.
These measurements guide the solver-specific inversion step selection
in Sec.~\ref{app:inversion_steps}.

\paragraph{Noise recovery consistency.}
Given an observation condition $\boldsymbol{c}$, we first sample
standard Gaussian noise
$\boldsymbol{\epsilon}\sim\mathcal{N}(\boldsymbol{0},\boldsymbol{I})$
and generate an action sequence $\boldsymbol{a}$ using
10-step Euler forward integration.
Starting from this action sequence, we then perform $N$
reverse integration steps with solver $S$ to obtain the
recovered noise $\hat{\boldsymbol{\epsilon}}_{S,N}$:
\begin{equation}
    \boldsymbol{a}
    =
    \Phi_{\mathrm{Euler},10}^{0 \rightarrow 1}
    (\boldsymbol{\epsilon};\boldsymbol{c}),
    \qquad
    \hat{\boldsymbol{\epsilon}}_{S,N}
    =
    \Phi_{S,N}^{1 \rightarrow 0}
    (\boldsymbol{a};\boldsymbol{c}).
    \label{eq:inversion_round_trip}
\end{equation}
Here, forward generation proceeds from noise at time $t=0$
to actions at time $t=1$, and reverse integration follows
the opposite direction.

For sample $i$, the noise recovery error is defined as
\begin{equation}
    \mathrm{MSE}^{\mathrm{noise}}_i(S,N)
    =
    \frac{1}{TA}
    \left\|
        \hat{\boldsymbol{\epsilon}}_{i,S,N}
        -
        \boldsymbol{\epsilon}_i
    \right\|_{\mathrm{F}}^2,
    \label{eq:noise_recovery_mse}
\end{equation}
where $T$ is the action sequence length, $A$ is the action
dimension, and $\|\cdot\|_{\mathrm{F}}$ denotes the Frobenius
norm over the $T \times A$ entries.
We report the mean error across test samples and use the
same random seeds and observation samples for all
configurations.
This metric measures the round-trip consistency of forward
action generation and reverse noise recovery, rather than
the action reconstruction error of a trained decoder.

\paragraph{Offline computational efficiency.}
We measure the mean per-sample time required to reverse
integrate an action sequence into structured noise.
Timing includes only reverse integration and excludes data
preprocessing and forward action generation.

\subsection{Inversion Step Selection and Computational Efficiency}
\label{app:inversion_steps}
\label{app:inversion_results}

\paragraph{Inversion step selection.}

As shown in Figure~\ref{fig:inversion_solver_comparison},
increasing the number of reverse integration steps does
not consistently reduce noise recovery error.
The errors of Euler and FireFlow generally increase before
leveling off at higher values.
SlerpFlow exhibits non-monotonic behavior at small step
counts and then remains relatively stable at approximately
1.2 MSE.

Because forward generation uses a fixed, finite-step Euler
integrator, these curves characterize the complete
round-trip procedure and do not directly measure the
numerical accuracy of the reverse solver in isolation.

For SlerpFlow, the mean noise recovery MSE is 1.2057,
1.1963, and 1.1915 at 15, 20, and 25 steps, respectively.
The relatively small changes over this range motivate
our choice of 15 inversion steps for SlerpFlow,
avoiding additional integration cost once the error
becomes relatively insensitive to the step count.
Together with the noise recovery and step-sensitivity analysis
for Euler and FireFlow, this analysis gives the three configurations
used for comparison: 120-step Euler, 50-step FireFlow, and
15-step SlerpFlow.
These are empirical operating configurations under the fixed
forward integration protocol, rather than step counts that
necessarily minimize noise recovery error.

\begin{figure}[t]
    \centering
    \includegraphics[width=\linewidth]
    {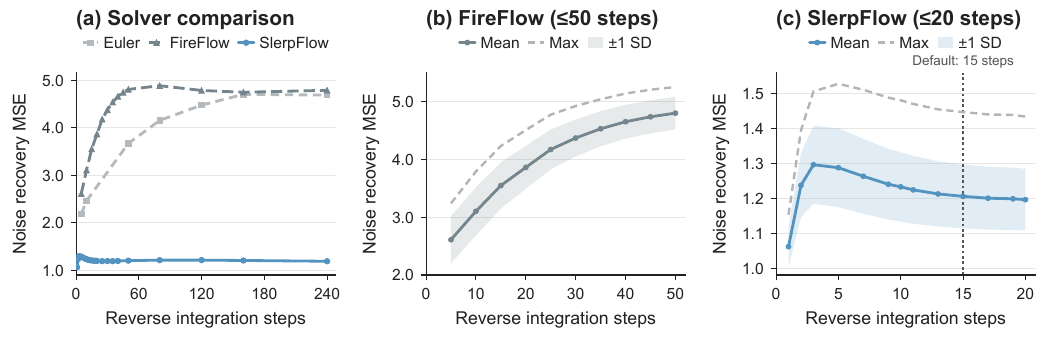}
    \caption{
        Noise recovery error and sensitivity to the number
        of reverse integration steps.
        (a) Mean noise recovery MSE for Euler, FireFlow,
        and SlerpFlow across step counts.
        (b) Detailed results for FireFlow with at most
        50 steps.
        (c) Detailed results for SlerpFlow with at most
        20 steps.
    }
    \label{fig:inversion_solver_comparison}
\end{figure}

\paragraph{Computational efficiency.}
Table~\ref{tab:inversion_efficiency} compares the offline inversion
cost of the selected configurations.
SlerpFlow with 15 steps requires 0.2527~s per sample,
compared with 0.2775~s for 50-step FireFlow and
0.3062~s for 120-step Euler.

\begin{table}[t]
    \centering
    \caption{
        Selected inversion step counts and offline computational cost.
        Timing includes only reverse integration.
        Lower time indicates faster inversion.
    }
    \label{tab:inversion_efficiency}
    \small
    \begin{tabular}{lcc}
        \toprule
        Solver & Steps & Time (s/sample) \\
        \midrule
        Euler & 120 & 0.3062 \\
        FireFlow & 50 & 0.2775 \\
        \textbf{SlerpFlow} & \textbf{15} & \textbf{0.2527} \\
        \bottomrule
    \end{tabular}
\end{table}

Among these configurations, 15-step SlerpFlow has the lowest
offline inversion cost and requires the fewest reverse integration
steps.
Its noise recovery error also changes little with further increases
to 20 or 25 steps, supporting this choice of inversion step count.

\subsection{Unconditional Action Reconstruction from Structured Noise}
\label{app:action_reconstruction}

\noindent\textbf{Supplementary question 2: Does structured noise
retain sufficient information for action reconstruction?}

\paragraph{Experimental procedure.}
Using the three inversion configurations selected in
Sec.~\ref{app:inversion_steps}, we first generate
source-policy actions by forward integration, invert them into
structured noise, train an unconditional decoder on the resulting
noise--action pairs, and evaluate action reconstruction accuracy.

Specifically, for each observation $\boldsymbol{c}_i$, we sample
$\boldsymbol{\epsilon}_i\sim\mathcal{N}(\boldsymbol{0},\boldsymbol{I})$
and construct a pair $(\boldsymbol{z}_i,\boldsymbol{a}_i)$ by
\begin{equation}
    \boldsymbol{a}_i
    =
    \Phi_{\mathrm{Euler},10}^{0\rightarrow1}
    (\boldsymbol{\epsilon}_i;\boldsymbol{c}_i),
    \qquad
    \boldsymbol{z}_i
    =
    \Phi_{S,N_S}^{1\rightarrow0}
    (\boldsymbol{a}_i;\boldsymbol{c}_i).
\end{equation}
Here, $N_S$ is the selected inversion step count for solver $S$,
and $\boldsymbol{z}_i$ is its resulting structured noise.
For each solver, we train a separate unconditional flow matching
decoder on the training pairs and reconstruct the source action as
\begin{equation}
    \hat{\boldsymbol{a}}_i
    =
    \Psi_{\theta,N_{\mathrm{dec}}}
    (\boldsymbol{z}_i),
    \label{eq:inversion_action_decoder}
\end{equation}
where $N_{\mathrm{dec}}$ is the number of decoding integration steps.
The decoder receives only structured noise, without observation
or tactile conditioning.
We evaluate reconstruction against the VLA-generated source actions
in the normalized action space:
\begin{equation}
    \mathrm{MSE}^{\mathrm{action}}
    =
    \frac{1}{N_{\mathrm{val}}TA}
    \sum_{i=1}^{N_{\mathrm{val}}}
    \left\|
        \hat{\boldsymbol{a}}_i-\boldsymbol{a}_i
    \right\|_{\mathrm{F}}^2,
    \label{eq:inversion_action_mse}
\end{equation}
where $N_{\mathrm{val}}$ is the number of validation samples.
We report this reconstruction MSE and the validation flow matching
loss $\mathcal{L}_{\mathrm{flow}}$ to compare the structured-noise
representations produced by the three selected configurations.

\paragraph{Control baselines.}
We introduce two baselines to contextualize the reconstruction error.
The first predicts the mean of all VLA-generated source actions in
the training set, computed separately at each time step and action
dimension:
\begin{equation}
    \bar{\boldsymbol{a}}_{\mathrm{train}}
    =
    \frac{1}{N_{\mathrm{train}}}
    \sum_{i\in\mathcal{D}_{\mathrm{train}}}
    \boldsymbol{a}_i
    \in\mathbb{R}^{T\times A},
    \label{eq:training_mean_action}
\end{equation}
where $N_{\mathrm{train}}=|\mathcal{D}_{\mathrm{train}}|$.
Its validation error is
\begin{equation}
    \mathrm{MSE}^{\mathrm{ref}}
    =
    \frac{1}{N_{\mathrm{val}}TA}
    \sum_{i=1}^{N_{\mathrm{val}}}
    \left\|
        \bar{\boldsymbol{a}}_{\mathrm{train}}-\boldsymbol{a}_i
    \right\|_{\mathrm{F}}^2.
    \label{eq:training_mean_action_mse}
\end{equation}
This baseline quantifies the error of a constant prediction
without sample-specific input.

The second baseline trains a separate unconditional decoder on
$(\boldsymbol{\epsilon}_i,\boldsymbol{a}_i)$ pairs, using the original
Gaussian noise sampled for VLA action generation as input and the
corresponding generated action as supervision:
\begin{equation}
    \boldsymbol{\epsilon}_i
    \sim\mathcal{N}(\boldsymbol{0},\boldsymbol{I}),
    \qquad
    \boldsymbol{a}^{\mathrm{rand}}_i
    =
    \Psi_{\theta_{\mathrm{rand}},N_{\mathrm{dec}}}
    (\boldsymbol{\epsilon}_i),
    \label{eq:original_noise_action_decoder}
\end{equation}
\begin{equation}
    \mathrm{MSE}^{\mathrm{rand}}
    =
    \frac{1}{N_{\mathrm{val}}TA}
    \sum_{i=1}^{N_{\mathrm{val}}}
    \left\|
        \boldsymbol{a}^{\mathrm{rand}}_i-\boldsymbol{a}_i
    \right\|_{\mathrm{F}}^2.
    \label{eq:original_noise_action_mse}
\end{equation}
Here, $\boldsymbol{\epsilon}_i$ is the stored noise used to generate
the corresponding source action, and $\theta_{\mathrm{rand}}$
denotes the separately trained decoder parameters.
The decoder receives only this noise, without observation or tactile
conditioning.

\paragraph{Data and episode split.}
We split 40 episodes into disjoint training and validation sets
at an 80\%/20\% ratio: 32 training episodes with 38,251 samples
and 8 validation episodes with 9,637 samples.
Each sample is an action chunk with $T=50$ steps.
All three solvers use the same episode split.
The validation set is used for checkpoint selection and
the reported reconstruction evaluation.

\paragraph{Results.}
Table~\ref{tab:inversion_solver_comparison} compares the two control
baselines with the three structured-noise decoders.
The training-set mean yields an action MSE of 0.035,
while the original-noise decoder achieves 0.034,
providing little improvement over the constant prediction.
In comparison, the structured-noise decoders achieve action MSEs
between 0.0024 and 0.0043.
SlerpFlow achieves the lowest action MSE (0.0024), approximately
93\% lower than either baseline, followed by FireFlow (0.0034)
and Euler (0.0043).
It also achieves the lowest flow matching loss (0.0013) among
the three structured-noise decoders.

\begin{table}[t]
    \centering
    \caption{
        Unconditional action reconstruction on all 9,637 validation
        samples, comparing two control baselines with structured
        noise produced by the selected inversion configurations.
        Each noise-input method uses a separately trained decoder.
        Action MSE measures reconstruction of the VLA-generated
        source actions in the normalized action space.
        Lower values are better for both metrics.
        Dashes indicate quantities that are not applicable or
        were not reported.
    }
    \label{tab:inversion_solver_comparison}
    \small
    \begin{tabular}{lccc}
        \toprule
        Method & Reversal steps & Action MSE & $\mathcal{L}_{\mathrm{flow}}$ \\
        \midrule
        Training-set mean & -- & 0.035 & -- \\
        Original-noise decoder & -- & 0.034 & -- \\
        \midrule
        Euler & 120 & 0.0043 & 0.0037 \\
        FireFlow & 50 & 0.0034 & 0.0029 \\
        \textbf{SlerpFlow} & \textbf{15}
        & \textbf{0.0024} & \textbf{0.0013} \\
        \bottomrule
    \end{tabular}
\end{table}

These results support two conclusions.
First, the substantially lower error than both control baselines
provides empirical evidence that structured noise retains sufficient
information for approximate reconstruction of the source-policy
actions without observation or tactile conditioning under the
evaluated protocol.
The comparison with the original-noise decoder further supports
using the flow-reversed representation for this reconstruction task.
Second, SlerpFlow produces structured noise with the best action
reconstruction performance among the three selected configurations,
achieving the lowest action MSE and flow matching loss.
This further supports our use of 15-step SlerpFlow as the default
inversion configuration.

\subsection{The Influence of Observations on Structured Noise.}
\label{app:obs_struct_noise}

\noindent\textbf{Supplementary question 3: Does the observation affect the structured noise and its decoding?}

\begin{figure}[!ht]
    \centering
    \includegraphics[width=0.8\linewidth]
    {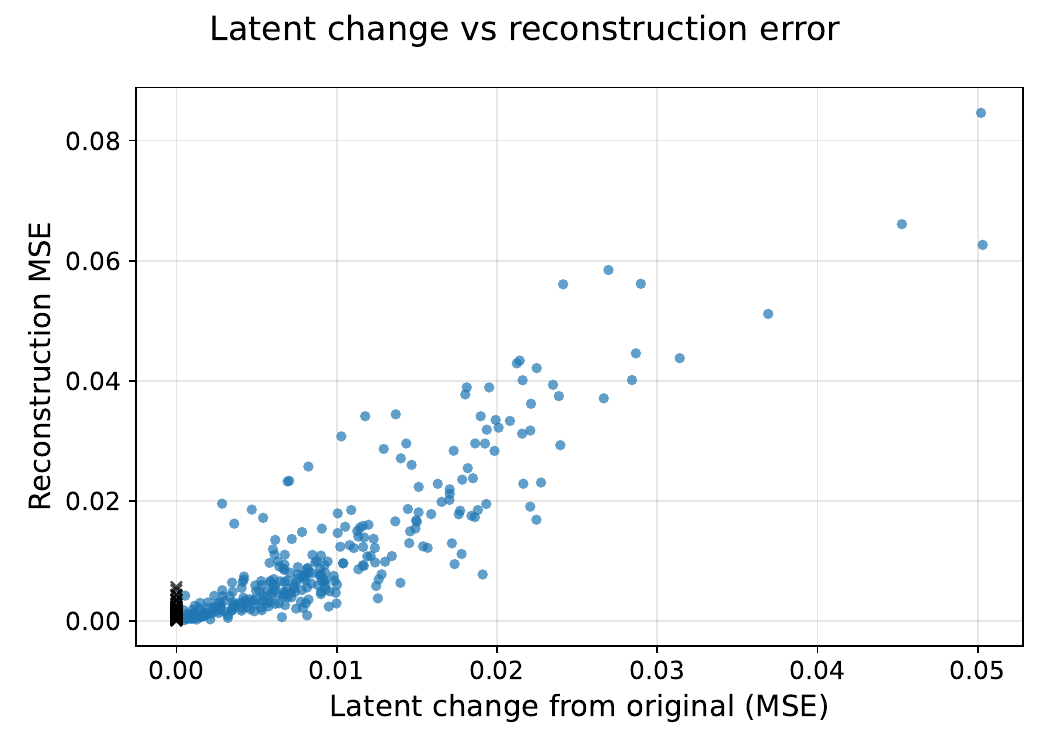}
    \caption{
        Observation-Induced Structured Noise Change vs. Action Reconstruction Error
    }
    \label{fig:observation-structured-noise}
\end{figure}

\paragraph{Influence of Observation Conditions on Structured Noise.}
To examine whether the observation condition used during flow reversal
affects the resulting structured noise, we sample 100 matched
observation--action pairs,
\[
\mathcal{D}_{\mathrm{test}}
=
\{(\boldsymbol{o}_j,\boldsymbol{a}_j)\}_{j=1}^{100}.
\]
We then randomly select four observation conditions,
indexed by
$\mathcal{I}=\{i_1,i_2,i_3,i_4\}\subset\{1,\ldots,100\}$,
and pair each selected observation with all 100 actions,
yielding 400 combinations
\[
\{(\boldsymbol{o}_{i_k},\boldsymbol{a}_j)\}_{
k=1,\ldots,4;\,j=1,\ldots,100}.
\]

For each combination, we perform observation-conditioned flow reversal
to obtain
\begin{equation}
    \boldsymbol{z}_{k,j}
    =
    \mathcal{R}_{\theta}
    \left(
        \boldsymbol{a}_j
        \mid
        \boldsymbol{o}_{i_k}
    \right),
\end{equation}
where $\mathcal{R}_{\theta}$ denotes the VLA flow-reversal operator.
For reference, we denote the structured noise obtained from the
original matched pair
$(\boldsymbol{o}_j,\boldsymbol{a}_j)$ as
\begin{equation}
    \boldsymbol{z}_{j}^{\star}
    =
    \mathcal{R}_{\theta}
    \left(
        \boldsymbol{a}_j
        \mid
        \boldsymbol{o}_j
    \right).
\end{equation}

We decode each $\boldsymbol{z}_{k,j}$ using the unconditional decoder
$\Psi_{\theta,N_{\mathrm{dec}}}$ trained for the default 15-step
SlerpFlow configuration in Sec.~\ref{app:action_reconstruction}:
\begin{equation}
    \hat{\boldsymbol{a}}_{k,j}
    =
    \Psi_{\theta,N_{\mathrm{dec}}}
    \left(\boldsymbol{z}_{k,j}\right).
\end{equation}
Because the decoder receives no observation input, differences in
$\hat{\boldsymbol{a}}_{k,j}$ induced by changing
$\boldsymbol{o}_{i_k}$ must be transmitted through the structured
noise representation.

For each mismatched observation--action pair, we measure the change in
structured noise relative to the matched condition,
\begin{equation}
    d^{z}_{ij}
    =
    \left\|
        \boldsymbol{z}_{jj}
        -
        \boldsymbol{z}_{ij}
    \right\|_2^2,
\end{equation}
and the corresponding deviation of the decoded action from the
original action,
\begin{equation}
    d^{a}_{ij}
    =
    \left\|
        \boldsymbol{a}_{j}
        -
        \hat{\boldsymbol{a}}_{ij}
    \right\|_2^2.
\end{equation}

Figure~\ref{fig:observation-structured-noise} plots $d^{z}_{ij}$
against $d^{a}_{ij}$.
We observe a positive correlation between changes in structured noise
and deviations in the decoded actions.
This result indicates that the observation condition affects not only
the inverted representation itself, but also the action recovered from
that representation, showing that observation-dependent information
is propagated through structured noise to the decoding process.

\section{Training and Deployment Details}
\label{app:hyperparameters}

This appendix reports the experimental setup, baseline training,
tactile revision (TR) network training, and baseline deployment
configurations.
VLA fine-tuning, two-stage baseline training, and baseline deployment
settings are summarized in Tables~\ref{tab:vla_training},
\ref{tab:tactile_training}, and~\ref{tab:deployment_config}, respectively. \textcolor{black}{VLA-Touch action-refinement training settings
are provided in Table~\ref{tab:vlatouch_training}.}
TR training settings are provided in
Tables~\ref{tab:tacfrs-training-details}
and~\ref{tab:tacfrs-objective-settings}.
Batch sizes are global. A dagger ($\dagger$) identifies an implementation
or launcher default rather than a checkpoint-verified setting.
Visuotactile representation pretraining is described separately in
Appendix~\ref{app:visuotactile_pretraining}.

\subsection{Experimental Setup}
\label{app:experimental_setup}

\paragraph{Computation.}
Model training uses NVIDIA H100 GPUs.
Real-world deployment and evaluation are performed on a workstation
equipped with an Intel Core Ultra 7 265K CPU and an NVIDIA RTX 5080 GPU.

\subsection{Baseline Training Configurations}
\label{app:training_config}

\noindent\textbf{VLA backbones.}\label{app:vla_training}
The bimanual SmolVLA and $\pi_{0.5}$ backbones use
20-dimensional state and action vectors.
Both use LoRA in the language component of the VLM; the action expert
is fully fine-tuned in SmolVLA and LoRA-adapted in $\pi_{0.5}$.
Both learning-rate schedules use warmup and cosine decay.

\begin{table}[!htbp]
    \centering
    \caption{\textbf{VLA fine-tuning.} Bimanual backbones without FRS.}
    \label{tab:vla_training}
    \small
    \setlength{\tabcolsep}{5pt}
    \renewcommand{\arraystretch}{1.12}

    \begin{tabularx}{\linewidth}{@{}
        >{\raggedright\arraybackslash}X
        >{\centering\arraybackslash}p{0.235\linewidth}
        >{\centering\arraybackslash}p{0.235\linewidth}
        @{\hspace{0.06\linewidth}}}
        \toprule
        \textbf{Hyperparameter}
            & \textbf{SmolVLA}
            & $\boldsymbol{\pi_{0.5}}$ \\
        \midrule

        \multicolumn{3}{@{}l}{\textit{Model adaptation}} \\
        Prediction horizon $H_{\mathrm{train}}$ & 50 & 50 \\
        VLM LoRA $(r,\alpha)$ & $(16,16)$ & $(16,16)$ \\
        Action-expert tuning & Full & LoRA \\
        Expert LoRA $(r,\alpha)$ & --- & $(32,32)$ \\

        \addlinespace[4pt]
        \multicolumn{3}{@{}l}{\textit{Optimization}} \\
        Global batch size & 128 & 128 \\
        Maximum updates & 30,000 & 40,000 \\
        Peak learning rate & $5\times10^{-5}$ & $2.5\times10^{-5}$ \\
        Final LR target & $2.5\times10^{-6}$ & $2.5\times10^{-6}$ \\
        Warmup updates & 1,500 & 1,000 \\
        Decay end update & 30,000 & 40,000 \\
        \bottomrule
    \end{tabularx}

    \par\vspace{3pt}
    \begin{minipage}{\linewidth}
        \footnotesize
        $r$: LoRA rank; $\alpha$: LoRA scaling parameter.
        The final LR is the schedule target, not necessarily the LR at
        the selected checkpoint. ---: not applicable.
    \end{minipage}
\end{table}

\noindent\textbf{DECO.}\label{app:deco_training}
Stage~1 trains the visual policy. Stage~2 freezes that policy and the
tactile encoder, and trains sensor embeddings, tactile attention
key/value projections, gates, and PI adapters.
Both stages predict 32 actions. Their default RGB resolution is
$256\times256$, and the default PI-adapter rank is 32.
Stage~2 additionally receives four $224\times224$ tactile RGB images
and retains the Stage~1 RGB and sampling configurations.
AdamW uses $(\beta_1,\beta_2)=(0.95,0.999)$.
The Stage~1 visual-backbone LR decays from $10^{-5}$ to
$5\times10^{-7}$; the policy/adapter LRs are listed in
Table~\ref{tab:tactile_training}.

\begin{table*}[!htbp]
    \centering
    \caption{\textbf{Two-stage baseline training.} Optimization settings
        for DECO and RDP.}
    \label{tab:tactile_training}
    \label{tab:deco_training}\label{tab:rdp_training}
    \small
    \setlength{\tabcolsep}{4pt}
    \renewcommand{\arraystretch}{1.14}
    \begin{tabularx}{\textwidth}{@{}>{\raggedright\arraybackslash}X
        *{4}{>{\centering\arraybackslash}p{0.158\textwidth}}@{}}
        \toprule
        & \multicolumn{2}{c}{\textbf{DECO}}
        & \multicolumn{2}{c}{\textbf{RDP}} \\
        \cmidrule(lr){2-3}\cmidrule(l){4-5}
        \textbf{Hyperparameter} & Stage~1 & Stage~2 & AT & LDP \\
        \midrule
        Optimizer & \multicolumn{4}{c}{AdamW} \\
        LR schedule & \multicolumn{4}{c}{Cosine; warmup as listed below} \\
        Main learning rate
            & $10^{-4}$ & $10^{-4}$ & $10^{-3}$ & $10^{-4}$ \\
        Final LR target
            & $5\times10^{-6}$ & $5\times10^{-6}$ & --- & --- \\
        Weight decay
            & $10^{-6}$ & $10^{-6}$ & $10^{-4}$ & $10^{-6}$ \\
        Warmup updates
            & $0^{\dagger}$ & $0^{\dagger}$
            & 100 & 500 \\
        \addlinespace[4pt]
        Global batch size
            & 8 or 32$^{\dagger}$ & 512$^{\dagger}$ & 64 & 64 \\
        Maximum epochs
            & 100 & 50 & 60 & 40 \\
        \bottomrule
    \end{tabularx}
    \par\vspace{3pt}
    \begin{minipage}{\textwidth}
        \footnotesize
        DECO Stage~1 batch defaults are 8 (local) or 32 (two-GPU DDP);
        Stage~2 uses a dedicated single-GPU launcher default of 512.
        These are alternatives, not a verified common training batch.
        ---: final LR not separately reported here.
    \end{minipage}
\end{table*}

\noindent\textbf{RDP.}\label{app:rdp_training}
The asymmetric tokenizer (AT) is trained first and frozen during
latent diffusion policy (LDP) training. The AT uses KL-regularized
action reconstruction; the LDP predicts diffusion noise with an MSE
objective. The AT has 4 encoder-output channels, 16 Gaussian latent
channels, and Conv/GRU hidden widths of 32/32. The LDP uses U-Net
widths $(512,1024,2048)$ and 100 diffusion training timesteps.
Neither stage accumulates gradients across minibatches;
EMA is disabled for AT and enabled for LDP with maximum decay 0.9999.

The training window contains 32 steps. Two visual observations are
sampled with stride two from a four-step raw observation window,
yielding an effective action horizon of $32-4+1=29$.
Tactile PCA features have 30 dimensions for bimanual tasks and
15 for right-arm tasks.

{\color{black}
\noindent\textbf{VLA-Touch.}\label{app:vlatouch_training}
We adapt VLA-Touch~\citep{bi2025vlatouch} to the same fine-tuned
$\pi_{0.5}$ backbone and 300 demonstrations per task as TacFRS.
For our markerless sensors, TacFRS's frozen tactile encoder replaces
marker-derived forces with 512-dimensional features extracted from
$224\times224$ images. Independent DINOv2 RGB features, proprioception,
and tactile features condition a trainable projection and 1D U-Net;
the VLA and both encoders remain frozen.
Training uses paired VLA predictions and expert actions with equally
weighted velocity, score, and drift losses.
Our implementation uses the latest observation and a
50-step refinement window.
\par}

\begin{table}[!htbp]
    \centering
    \color{black}
    \caption{\textbf{VLA-Touch refinement training.}
Architecture and optimization settings for the evaluated baseline.}
    \label{tab:vlatouch_training}
    \small
    \setlength{\tabcolsep}{5pt}
    \renewcommand{\arraystretch}{1.10}
    \begin{tabularx}{\linewidth}{@{}
        >{\raggedright\arraybackslash}X
        >{\raggedright\arraybackslash}p{0.40\linewidth}@{}}
        \toprule
        \textbf{Hyperparameter} & \textbf{Setting} \\
        \midrule

        \multicolumn{2}{@{}l}{\textit{Architecture and formulation}} \\
        Controller architecture & 1D U-Net \\
        Conditioning embedding dimension & 256 \\
        Tactile dimension
            &  512 per sensor \\
        Observation history length & 1 (latest frame) \\
        Refinement window length & 50 \\
        Interpolant type & Linear \\
        Loss weights (velocity / score / drift) & $(1,1,1)$ \\

        \midrule
        \multicolumn{2}{@{}l}{\textit{Optimization}} \\
        Optimizer & AdamW \\
        Global batch size & 128 \\
        Peak learning rate & $10^{-4}$ \\
        Weight decay & $10^{-6}$ \\
        Maximum epochs & 400 \\
        Learning-rate schedule & Cosine \\
        \bottomrule
    \end{tabularx}
\end{table}

\subsection{Tactile Revision Network Training}
\label{app:tacfrs-training-details}

We train the TR network after vision-only VLA fine-tuning,
using a smaller demonstration dataset than that used for VLA fine-tuning.
The base VLA and tactile image encoder remain frozen.
The trainable components are the tactile-history encoder, reference and
state projections, and conditional velocity field.
Tables~\ref{tab:tacfrs-training-details}
and~\ref{tab:tacfrs-objective-settings} summarize the network,
optimization, and integration settings for the two bimanual backbones.

\paragraph{Optimization.}
We use linear learning-rate warmup followed by cosine decay.
State-token dropout is applied to the entire token during training
and disabled during evaluation and inference.

\begin{table}[t]
  \centering
  \caption{Network architecture and optimization settings for bimanual
  TR training. Epoch counts specify maximum training budgets.}
  \label{tab:tacfrs-training-details}
  \small
  \setlength{\tabcolsep}{4pt}
  \renewcommand{\arraystretch}{1.08}
  \begin{tabular}{@{}
    >{\raggedright\arraybackslash}p{\dimexpr0.48\linewidth-8pt\relax}
    >{\centering\arraybackslash}p{\dimexpr0.26\linewidth-4pt\relax}
    >{\centering\arraybackslash}p{\dimexpr0.26\linewidth-4pt\relax}@{}}
    \toprule
    \textbf{Hyperparameter} & \textbf{SmolVLA} & $\boldsymbol{\pi_{0.5}}$ \\
    \midrule
    \multicolumn{3}{@{}l}{\textit{Architecture and inputs}} \\
    Base VLA & Frozen & Frozen \\
    Tactile image encoder & Frozen & Frozen \\
    Transformer width / layers & 256 / 6 & 256 / 6 \\
    Attention heads / MLP ratio & 4 / 4 & 4 / 4 \\
    GRU layers / hidden size & 1 / 256 & 1 / 256 \\
    Tactile feature dimension & 512 & 512 \\
    Tactile image resolution & $224\times224$ & $224\times224$ \\
    Tactile sensor streams & 4 & 4 \\
    Tactile history length & 5 & 10 \\
    History stride (frames) & 3 & 3 \\
    Training-frame stride & 5 & 5 \\
    Action horizon & 50 & 50 \\
    Physical action dimension & 20 & 20 \\
    \midrule
    \multicolumn{3}{@{}l}{\textit{Optimization}} \\
    Optimizer & AdamW & AdamW \\
    Peak learning rate & $10^{-4}$ & $10^{-4}$ \\
    Weight decay & $10^{-4}$ & $10^{-4}$ \\
    Gradient clipping norm & 1.0 & 1.0 \\
    Batch size & 64 & 128 \\
    Maximum epochs & 30 & 50 \\
    Warmup epochs & 1 & 2 \\
    Learning-rate schedule & Cosine & Cosine \\
    Minimum / peak learning rate & 0.1 & 0.1 \\
    State-token dropout & 0.1 & 0.1 \\
    Validation interval (epochs) & 2 & 5 \\
    Validation fraction & 0.1 & 0.1 \\
    Random seed & 42 & 42 \\
    \bottomrule
  \end{tabular}
\end{table}

The TR network conditions on tactile history, the contact-free reference,
and proprioceptive state. The reference is fixed, and the same condition
construction is used during training and inference, apart from
training-only state-token dropout.
For each backbone, both arms share the gate hyperparameters but compute
their weights from their own tactile sensors.
The sigmoid output is used directly as the interpolation weight, without
additional thresholding or clipping.

\begin{table}[t]
  \centering
  \caption{Supervision and numerical integration settings for bimanual
  TR training. The objective contains only flow matching and endpoint
  reconstruction.}
  \label{tab:tacfrs-objective-settings}
  \small
  \setlength{\tabcolsep}{4pt}
  \renewcommand{\arraystretch}{1.08}
  \begin{tabular}{@{}
    >{\raggedright\arraybackslash}p{\dimexpr0.48\linewidth-8pt\relax}
    >{\centering\arraybackslash}p{\dimexpr0.26\linewidth-4pt\relax}
    >{\centering\arraybackslash}p{\dimexpr0.26\linewidth-4pt\relax}@{}}
    \toprule
    \textbf{Hyperparameter} & \textbf{SmolVLA} & $\boldsymbol{\pi_{0.5}}$ \\
    \midrule
    Gate midpoint $\tau$ & 0.4 & 0.65 \\
    Gate temperature $T_g$ & 0.1 & 0.15 \\
    Flow-matching weight & 1 & 1 \\
    Endpoint weight $\lambda_{\mathrm{end}}$ & 4 & 4 \\
    Flow-time sampling & $\mathcal U(0,1)$ & $\mathcal U(0,1)$ \\
    \midrule
    VLA reversal solver & SlerpFlow & SlerpFlow \\
    VLA reversal steps & 15 & 15 \\
    TR forward solver & FireFlow & FireFlow \\
    Endpoint integration steps $K$ & 10 & 10 \\
    Validation integration steps & 10 & 10 \\
    \bottomrule
  \end{tabular}
\end{table}

For arm $r\in\{L,R\}$, the target is
\begin{equation}
  Y_t^{(r)}
  =\bigl(1-\alpha_r(t)\bigr)a_t^{\mathrm{VLA},(r)}
   +\alpha_r(t)a_t^{\mathrm{GT},(r)}.
\end{equation}
We concatenate these targets along the action dimension and train one
joint conditional velocity field. For an error tensor associated with
arm $r$, we define
$\|E^{(r)}\|_{\mathrm{act},r}^{2}
=\|E^{(r)}\|_F^2/(Hd_r)$, where $d_r$ is that arm's action dimension.
The two bimanual losses are
\begin{equation}
  \begin{aligned}
    \mathcal L_{\mathrm{FM}}^{\mathrm{bi}}
    &=\mathbb E\!\left[
      \frac{1}{2}\sum_{r\in\{L,R\}}
      \left\|v_\theta^{(r)}(x_{t,u},u;C_t)
        -\bigl(Y_t^{(r)}-z_t^{(r)}\bigr)
      \right\|_{\mathrm{act},r}^{2}\right],\\
    \mathcal L_{\mathrm{end}}^{\mathrm{bi}}
    &=\mathbb E\!\left[
      \frac{1}{2}\sum_{r\in\{L,R\}}
      \left\|\widehat a_{\theta,t}^{(r)}-Y_t^{(r)}
      \right\|_{\mathrm{act},r}^{2}\right].
  \end{aligned}
  \label{eq:tacfrs-bimanual-losses}
\end{equation}
Here, the expectations follow the training distribution and flow-time
sampling in Sec.~\ref{sec:learning-objective}; flow-time sampling applies
only to the flow-matching term. The final objective is
$\mathcal L_{\mathrm{TacFRS}}^{\mathrm{bi}}
=\mathcal L_{\mathrm{FM}}^{\mathrm{bi}}
+4\mathcal L_{\mathrm{end}}^{\mathrm{bi}}$.
Both terms therefore preserve equal weighting between arms, without
introducing additional objectives.

Endpoint reconstruction penalizes the mean squared error to the mixed
target itself. We backpropagate through the complete $K$-step TR decoding
trajectory. The frozen VLA's action predictions and reversed flow states
are cached before TR optimization; its reverse integration is not part
of the TR gradient graph.
Training-frame subsampling controls the temporal density of training
examples and does not specify the ratio of TR to VLA demonstrations.

\subsection{Baseline Deployment Configurations}
\label{app:deployment_config}

Let $f_a$ denote the action time-grid frequency, $H$ the prediction
horizon, $K$ the number of actions dispatched per scheduling cycle,
and $N_s$ the number of sampling iterations. For RDP, $H$ is the
effective horizon after accounting for observation history.
The low-level controller frequency is $f_c=80$~Hz in all listed
configurations. Sampling iterations are distinct from $H$ and $K$.

\begin{table*}[!htbp]
    \centering
    \caption{\textbf{Deployment settings.} Frequencies are configured
        targets, not measured throughput.}
    \label{tab:deployment_config}
    \small
    \setlength{\tabcolsep}{5pt}
    \renewcommand{\arraystretch}{1.16}
    \begin{tabularx}{\textwidth}{@{}>{\raggedright\arraybackslash}X
        *{4}{>{\centering\arraybackslash}p{0.085\textwidth}}
        >{\raggedright\arraybackslash}p{0.21\textwidth}@{}}
        \toprule
        \textbf{Policy} & $f_a$ (Hz) & $H$ & $K$ & $N_s$ & \textbf{Execution} \\
        \midrule
        SmolVLA (w/o FRS) & 30 & 50 & 50 & 10 & Chunkwise \\
        $\pi_{0.5}$ (w/o FRS) & 30 & 50 & 50 & 10 & Chunkwise \\
                \textcolor{black}{VLA-Touch ($\pi_{0.5}$)}
            & \textcolor{black}{30}
            & \textcolor{black}{50}
            & \textcolor{black}{50}
            & \textcolor{black}{10}
            & \textcolor{black}{Chunkwise} \\
        \addlinespace[3pt]
        DECO Stage~1 & 30 & 32 & 32 & $5$ & Chunkwise \\
        DECO Stage~2 & 30 & 32 & 32 & $5$ & Chunkwise \\
        \addlinespace[3pt]
        RDP & 30 & 29 & 1 & 8 & Asynchronous \\
        \bottomrule
    \end{tabularx}
    \par\vspace{3pt}
    \begin{minipage}{\textwidth}
        \footnotesize
        VLA rows are bimanual. For DECO, $N_s=5$ is the export default.
    \end{minipage}
\end{table*}

\noindent\textbf{Execution timing.}
The nominal duration covered by $K$ action intervals is
\begin{equation}
    \Delta t_{\mathrm{nominal}} = K/f_a.
    \label{eq:nominal_action_duration}
\end{equation}
This gives 1.67~s for the VLA rows and approximately 1.07~s for DECO.
These durations exclude inference and communication overhead and are
not end-to-end latency measurements.

\noindent\textbf{Asynchronous RDP.}
Background planning requests are capped at 6~Hz. New plans normally
become eligible for adoption after 16 steps on the 30~Hz action grid
($16/30\approx0.53$~s), provided a valid completed plan is available.
An earlier switch is allowed when the active plan approaches the end
of its effective horizon. Meanwhile, the foreground loop uses the
latest tactile observation to decode one action. Thus, $K=1$ denotes
single-action dispatch, not replanning at every step.

\begingroup
\color{black}

\subsection{Runtime Measurements}
\label{app:runtime_measurements}

\paragraph{Measurement protocol.} We measure runtime on an NVIDIA RTX 5080 using high-resolution monotonic wall-clock timers and JAX synchronization. Each test condition comprises 10 chunks of 50 actions, yielding 10 reverse-integration measurements and 500 tactile-revision measurements. The configured 30 Hz rate refers to the target intra-chunk tactile-revision update rate.

\paragraph{Reverse-integration overhead.} Under continuous execution, reverse integration takes $196.29 \pm 1.46\,\mathrm{ms}$ per chunk including preparation, with $152.49 \pm 1.05\,\mathrm{ms}$ attributable to integration itself. The resulting structured noise is computed once per chunk and cached for all 50 actions, so this initialization cost is incurred once per chunk.

\paragraph{Tactile-revision runtime.} The tactile revision network contains 7.52M trainable parameters. Its full revision pipeline takes $15.74 \pm 26.25\,\mathrm{ms}$ per update. With revisions scheduled at 30 Hz, the measured mean intra-chunk update rate is 29.76 Hz over 500 updates.

\par
\endgroup
\section{Visuotactile Representation Pretraining}
\label{app:visuotactile_pretraining}

\subsection{Pretraining Framework}
\label{app:pretraining_framework}

We follow the visuotactile contrastive pretraining approach
of ViTaMIn \citep{liu2025vitamin}: masked visual observations
at the current timestep are fused with tactile information,
and the resulting representation is aligned with the
embedding of the unmasked visual observation at the next
timestep.
We extend this framework with a temporal tactile encoder
and a contrastive learning mechanism tailored to bimanual
sequential data.

\begin{figure}[t]
    \centering
    \includegraphics[width=\linewidth]{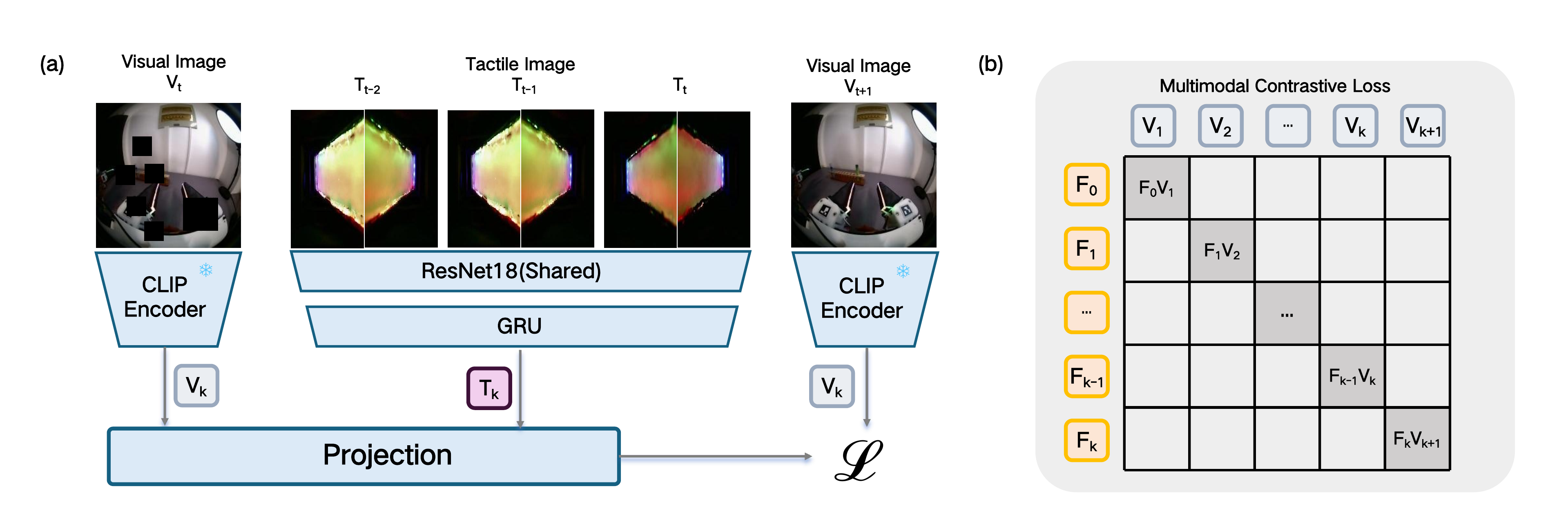}
    \caption{
        Visuotactile representation pretraining.
        A shared ResNet-18 and a GRU encode temporal tactile
        information, which is fused with masked visual features
        and aligned with the next-step unmasked visual embedding
        through contrastive learning.
    }
    \label{fig:tactile_pretraining}
\end{figure}

\subsection{Temporal Tactile Encoding}
\label{app:temporal_tactile_encoding}

As illustrated in Figure~\ref{fig:tactile_pretraining}(a),
we combine a shared ResNet-18 backbone with a shared
gated recurrent unit (GRU) to encode tactile histories.
For each tactile stream, ResNet-18 extracts features
from the current and two preceding sampled frames,
and the GRU aggregates them into a temporal representation.
This design incorporates the evolution of contact states
rather than relying solely on single-frame tactile appearance.

For tactile stream $j$, the pretraining representation is
\begin{equation}
    h_{t,\mathrm{pre}}^{(j)}
    =
    g_{\eta_{\mathrm{pre}}}
    \left(
        \left(f_{\psi}(T_i^{(j)})\right)
        _{i \in \mathcal{H}_{t}^{\mathrm{pre}}}
    \right),
    \label{eq:pretraining_tactile_representation}
\end{equation}
where $f_{\psi}$ denotes the ResNet-18 image encoder,
$g_{\eta_{\mathrm{pre}}}$ denotes the pretraining GRU,
and $\mathcal{H}_{t}^{\mathrm{pre}}$ contains the indices
of the current and two preceding sampled frames.
Both modules share their respective parameters across
tactile streams during pretraining.

For each wrist, the temporal features from its two
tactile streams are concatenated with the masked current
visual features extracted by a frozen CLIP ViT-B/16
encoder.
The concatenated features are projected into the
512-dimensional CLIP embedding space and aligned with
the embedding of the next unmasked visual observation,
extracted by the same frozen visual encoder.
We use symmetric InfoNCE as the base alignment objective,
with the contrastive training extensions described below.

\subsection{Extensions to Contrastive Learning}
\label{app:contrastive_extensions}

We adapt the contrastive training procedure in three ways.

\paragraph{Memory queue and hard negative sampling.}
We maintain a queue of target visual embeddings from
previous iterations to expand the negative candidate pool.
For each query, we select the top-$K$ eligible negatives
with the highest embedding similarity.

\paragraph{Wrist-specific contrastive sampling.}
We restrict contrastive comparisons to samples from
the same wrist, constructing the left- and right-wrist
comparisons separately.

\paragraph{Multiple temporal positives.}
Samples from the same trajectory and wrist whose temporal
indices fall within a $\pm w$ neighborhood are treated
as additional positives.
We aggregate positive logits using log-sum-exp rather
than retaining only a single positive.
This is intended to reduce the ambiguity associated
with treating temporally neighboring observations
as negatives.

\subsection{Training and Evaluation}
\label{app:pretraining_evaluation}

We pretrain on a bimanual UMI dataset containing
1,019 trajectories and approximately 145,000 training
samples.
Training uses the AdamW optimizer with a cosine annealing
learning-rate schedule, a batch size of 64, and a
contrastive temperature of 0.07.
We mask 30\% of the current visual image.

We evaluate the learned representations through
cross-modal retrieval.
Each visuotactile embedding serves as a query to retrieve
its matching future visual observation from a candidate
pool containing one matching future image and 31 randomly
sampled negative images from the same wrist.
We report Recall@1, defined as the fraction of queries
for which the matching future image is ranked first.

\subsection{Pretraining Results}
\label{app:pretraining_results}

The best validation checkpoint, obtained at epoch 6,
achieves an overall Recall@1 of 97.9\%, with 97.6\%
for the left wrist and 98.3\% for the right wrist.
These results indicate accurate retrieval of the paired
next-step visual observations under the 32-candidate
evaluation protocol.
Because each query contains both visual and tactile
information, this metric evaluates joint visuotactile
alignment rather than the contribution of tactile
input alone.

After pretraining, we retain the pretrained ResNet-18
backbone as the frozen tactile image encoder.
The GRU trained during pretraining is not reused in the
downstream tactile revision network.
The revision network uses a separate GRU trained with
the action-revision objective.
Its tactile-history representation is
\begin{equation}
    h_{t,\mathrm{TR}}^{(j)}
    =
    g_{\eta_{\mathrm{TR}}}
    \left(
        \left(f_{\psi^\star}(T_i^{(j)})\right)
        _{i \in \mathcal{H}_{t}^{\mathrm{TR}}}
    \right),
    \label{eq:downstream_tactile_representation}
\end{equation}
where $\psi^\star$ denotes the pretrained ResNet-18
parameters, $\eta_{\mathrm{TR}}$ denotes the parameters
of the separate downstream GRU, and
$\mathcal{H}_{t}^{\mathrm{TR}}$ contains the sampled
history indices used by the tactile revision network.
During downstream training, $\psi^\star$ remains frozen,
while $\eta_{\mathrm{TR}}$ is optimized without reusing
the pretraining GRU parameters $\eta_{\mathrm{pre}}$.
\end{document}